\documentclass[10pt,letterpaper,twocolumn]{article}
\ifdefined\pdfminorversion\pdfminorversion=7\relax\fi
\usepackage{preprint}
\graphicspath{{figs/}}

\title{Beyond Known-Class Prompts:\\ Sparse Factor Objectness for Open-World Object Detection}
\shorttitle{Sparse Factor Objectness for Open-World Object Detection}
\author{Wu Chongyang\qquad Ying Wei\textsuperscript{*}}
\shortauthors{Wu Chongyang and Ying Wei}
\affiliation{Northeastern University, Shenyang, China}
\email{wuzhongyang@mails.neu.edu.cn}
\correspondingemail{weiying@ise.neu.edu.cn}
\hypersetup{
  pdftitle={Beyond Known-Class Prompts: Sparse Factor Objectness for Open-World Object Detection},
  pdfauthor={Wu Chongyang and Ying Wei},
  pdfsubject={Open-world object detection},
  pdfkeywords={Open-world object detection, open-vocabulary detection, objectness, sparse autoencoders}
}

\definecolor{urecallshade}{HTML}{FFFFED}
\definecolor{urecallhead}{HTML}{FFFFED}
\definecolor{metricblue}{HTML}{EDF6FF}
\definecolor{newclsgray}{gray}{0.88}
\newcommand{\incell}[1]{\cellcolor{newclsgray}#1}

\teaser{%
  \includegraphics[width=.94\linewidth]{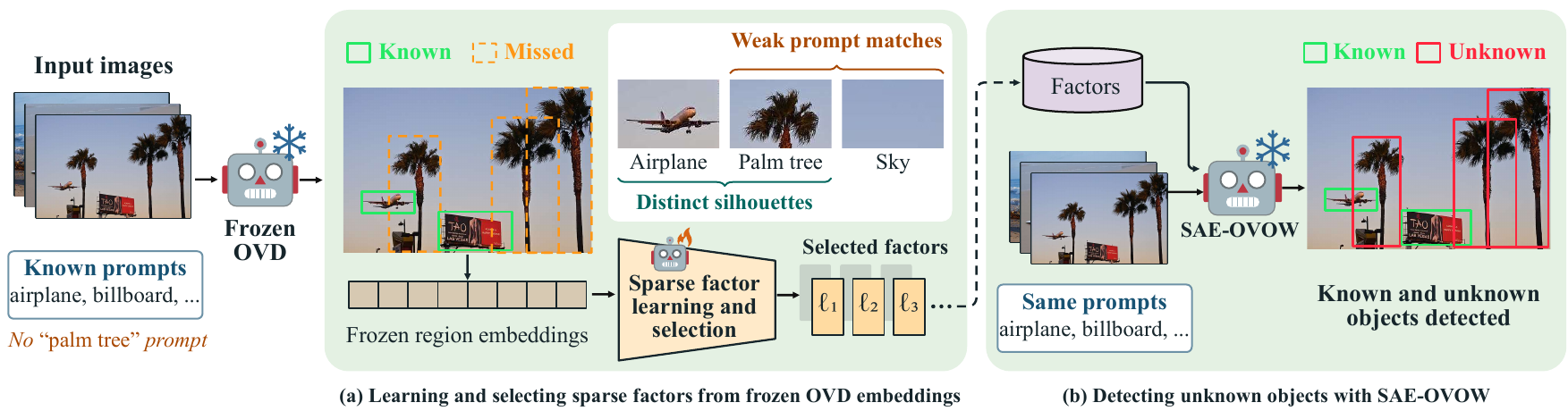}
  \caption{\textbf{Discovering objects beyond the prompt vocabulary.} (a) The frozen OVD detects the airplane (green) but misses the palm trees (dashed orange). Both a tree and the sky can match the available prompts weakly. The inset illustrates how a silhouette could help distinguish them. (b) Given the same prompts, SAE-OVOW detects unfamiliar objects (red) without a \emph{palm tree} prompt.}
  \label{fig:motivation}%
}

\begin{document}
\maketitle

\begin{abstract}
Open-world object detection requires a detector to localize unfamiliar objects before their class names become available and to recognize them by name as its vocabulary expands.
Although open-vocabulary detectors can recognize new categories from text prompts, an unfamiliar object and a background region can both match every known prompt weakly, making them difficult to distinguish by class scores alone.
We propose SAE-OVOW, a framework that estimates objectness from sparse visual factors in the region embeddings of a frozen open-vocabulary detector.
A sparse autoencoder learns a dictionary from proposals matched to annotated objects, but reconstruction alone cannot distinguish factors specific to known classes from those that also respond to unfamiliar objects.
We use the full dictionary, known-class uncertainty, and spatial constraints to mine potential unknown objects, then select complementary factors that activate reliably and exhibit similar response distributions on matched and mined regions.
At inference, we pool the selected activations into a score termed sparse factor objectness and combine it with known-class uncertainty to distinguish unfamiliar objects from both background and known instances.
SAE-OVOW achieves the highest unknown recall among the evaluated methods in all six discovery tasks on M-OWODB and S-OWODB, and the gains over uncertainty alone persist across four additional frozen detectors on M-OWODB.
\end{abstract}

\section{Introduction}

Open-world object detection (OWOD) requires a detector to recognize known objects and localize unfamiliar ones whose names are absent from its current vocabulary~\cite{joseph2021towards,gupta2022ow,ma2023cat,li2024open}. A category can be unknown in the current task even if it appeared during pretraining. The same object can therefore require different predictions across tasks. Before a category is annotated, the detector must locate its instances and assign them a common unknown label. Once annotations become available, it must recognize the new category by name while continuing to detect previously known classes. Open-vocabulary detectors (OVDs) are well suited to this transition because they match region embeddings to text prompts~\cite{gu2021open,minderer2022simple,cheng2024yolo}. Adding a new text prompt lets a frozen OVD assign a class name to a previously unnamed region. Before that prompt exists, however, the detector must decide which regions contain objects despite having no class name to guide the search.

A region can match every known prompt weakly for several reasons. In Fig.~\ref{fig:motivation}(a), the frozen detector recognizes the airplane but misses the palm trees. Adding a \emph{palm tree} prompt could help the detector name them, but choosing that prompt would already require knowing which category is missing. Under the original vocabulary, a tree and a nearby patch of sky may both receive low scores. A partially occluded airplane could also score poorly if the visible portion lacks the features needed for recognition. The three regions can thus have similar scores while requiring different decisions. The detector should flag the tree as unknown, discard the sky, and retain the airplane as a known object. The maximum class score measures how closely a region matches the supplied prompts~\cite{liao2025mtuning,li2024open}. Ranking proposals by the complement of that score alone can favor background and poorly recognized objects alongside unfamiliar ones.

Existing OWOD methods estimate objectness~\cite{zohar2023prob,zhang2025open}, mine pseudo-labels for unfamiliar objects~\cite{fang2025unsupervised,wang2023random,pan2026learning}, model uncertainty~\cite{zhao2023revisiting,yavuz2024o1o,xia2026evidential}, or separate localization from classification~\cite{zhang2026decoupling}. A relevant approach, OW-OVD~\cite{xi2025owovd}, describes visual attributes shared across categories in natural language. It selects attributes whose matching scores follow similar distributions on annotated and unannotated regions and penalizes redundancy among the selected descriptions. This gives the detector evidence of object presence even when a class name is missing. The resulting objectness score, however, depends on which visual properties the attribute descriptions capture. We ask whether we can identify visual patterns shared across categories directly from the region embeddings of a frozen OVD without first describing these patterns in natural language.

Consider the silhouettes of the airplane and palm trees against the sky in Fig.~\ref{fig:motivation}(a). Although the two outlines differ in shape, each separates a bounded object from its surroundings. A visual feature that responds to this boundary could help localize both objects without identifying either category. Isolating a response of this kind is difficult because a visual property can span several embedding dimensions, each of which may encode multiple properties~\cite{lim2025sparse,pach2025sparse}. A sparse dictionary represents a region as a combination of a few directions~\cite{ma2024instance}, with each coefficient measuring the response of one visual factor. We can then track the same factor across regions that differ in appearance and category. Yet a feature specific to aircraft and a feature shared by many objects can both help reconstruct an airplane embedding. Reconstruction error alone cannot tell us which feature will remain useful beyond the known classes. We therefore examine whether a factor that responds to annotated objects also responds to plausible objects outside the vocabulary. Using all unannotated regions for this comparison risks selecting factors that respond to background textures.

We propose SAE-OVOW to identify visual factors that provide evidence of object presence beyond the current vocabulary. We first train a sparse autoencoder (SAE) to reconstruct the region embeddings of proposals matched to annotated objects while keeping the OVD frozen. To obtain a comparison set, we use the full dictionary to find regions with strong pooled activations and weak matches to known prompts. We suppress duplicate proposals and exclude regions whose anchor centers fall inside annotated boxes. These mined regions can still include background, so we use them to compare factor responses without treating them as labeled unknown objects. We favor factors with similar response distributions on matched and mined regions. Since a factor that rarely activates can satisfy this criterion in both groups, we check the frequency and strength of positive activations. A penalty on similar decoder directions discourages the selection of redundant factors. At inference, we pool the positive activations of selected factors into a class-agnostic score, termed \emph{sparse factor objectness}, and combine it with known-class uncertainty to detect unfamiliar objects (Fig.~\ref{fig:motivation}(b)). On the first M-OWODB task, replacing the selected factors while keeping their number fixed reduces unknown recall.

Our contributions are threefold.
\begin{itemize}[before=\interlinepenalty10000]

\item We derive sparse factor objectness from the region embeddings of a frozen detector. This score provides evidence of object presence even when the available prompts match a region weakly.

\item We use the full SAE dictionary to mine a comparison set and select a smaller set of factors for inference. This separates the search for candidate objects from the choice of factors used to score them.

\item We evaluate SAE-OVOW on three OWOD benchmarks and across multiple detector architectures. Replacing selected factors at a fixed set size isolates how the choice of factors affects unknown recall.
\end{itemize}

\section{Related Work}

\noindent\textbf{Open-World Object Detection.} OWOD methods distinguish unknown objects from background while expanding the set of recognizable classes~\cite{joseph2021towards,gupta2022ow,ma2023cat}. They separate objectness from class identity~\cite{sun2024orthogonality,majee2025looking,heo2026detecting}, mine unknown instances~\cite{fang2025unsupervised,wang2023random}, estimate uncertainty~\cite{zhao2023revisiting,yavuz2024o1o}, or transfer knowledge from foundation models~\cite{ma2025skdf,lv2026knowing}. COBRA~\cite{pan2026learning} compares candidate and known regions through centered kernel alignment, while ENC-DETR~\cite{xia2026evidential} combines semantic and spatial evidence with uncertainty estimates. Attributes shared across classes also support zero-shot detection~\cite{zhu2020zeroshot} and object discovery~\cite{zohar2023open,xi2024umb,yang2025detecting,liu2024attribute}. OW-VAP~\cite{xi2025ow} learns an attribute parser. OW-OVD~\cite{xi2025owovd} selects text attributes by comparing their responses on annotated and unannotated regions using Jensen--Shannon divergence (JSD) and penalizing redundancy. We adapt this selection principle to visual factors learned from region embeddings. Here the comparison set matters because unmatched regions include background, and an inactive factor can have equally low responses in both groups.

\par\smallskip
\noindent\textbf{Open-Vocabulary Object Detection.} OVDs use language to recognize classes that lack box annotations during training. HiMo-CLIP~\cite{wu2026himoclip} aligns images with descriptions at different levels of detail, while dense prediction~\cite{chng2026aligning,liang2026local} and visual grounding~\cite{wang2025masked,mi2026grounding} require local correspondence. ViLD~\cite{gu2021open} aligns region features with crop and text embeddings, and OWL-ViT~\cite{minderer2022simple} matches image tokens to text queries. GLIP~\cite{li2022grounded} and Grounding DINO~\cite{liu2024groundingdino} also use language to guide localization. YOLO-World~\cite{cheng2024yolo} integrates text into multiscale features, while DST-Det~\cite{xu2025dstdet} assigns novel class labels to proposals that would otherwise receive background supervision. For image-level out-of-distribution (OOD) detection, CoEvo~\cite{tang2026coevo} adapts visual and textual proxies at test time. In OWOD, a detector must also localize the unfamiliar object and distinguish it from nearby background, even when neither region matches a known prompt.

\par\smallskip
\noindent\textbf{Sparse Visual Representations.} A small subset of units in a pretrained model can carry useful detection signals. LAKE~\cite{li2026lake} identifies neurons sensitive to anomalies using normal examples. DiffNeuron~\cite{gao2026diffneuron} ranks neurons by how strongly activation differences distinguish targets from background. An SAE learns a new set of directions by reconstructing each embedding with a few elements of an overcomplete dictionary~\cite{zhang2026sae}. PatchSAE~\cite{lim2025sparse} localizes patches that activate individual factors in CLIP. Other work measures semantic selectivity and tests how interventions on factors affect predictions~\cite{pach2025sparse}. Inspecting the most responsive examples can reveal recurring visual patterns~\cite{cunningham2024sparse,lim2025sparse}, but a coherent pattern may describe a particular class or its surroundings. We therefore evaluate whether the selected factors respond to unfamiliar objects and whether replacing them changes detection recall.

\begin{figure}[!t]
  \centering
  \includegraphics[pagebox=cropbox,width=\columnwidth]{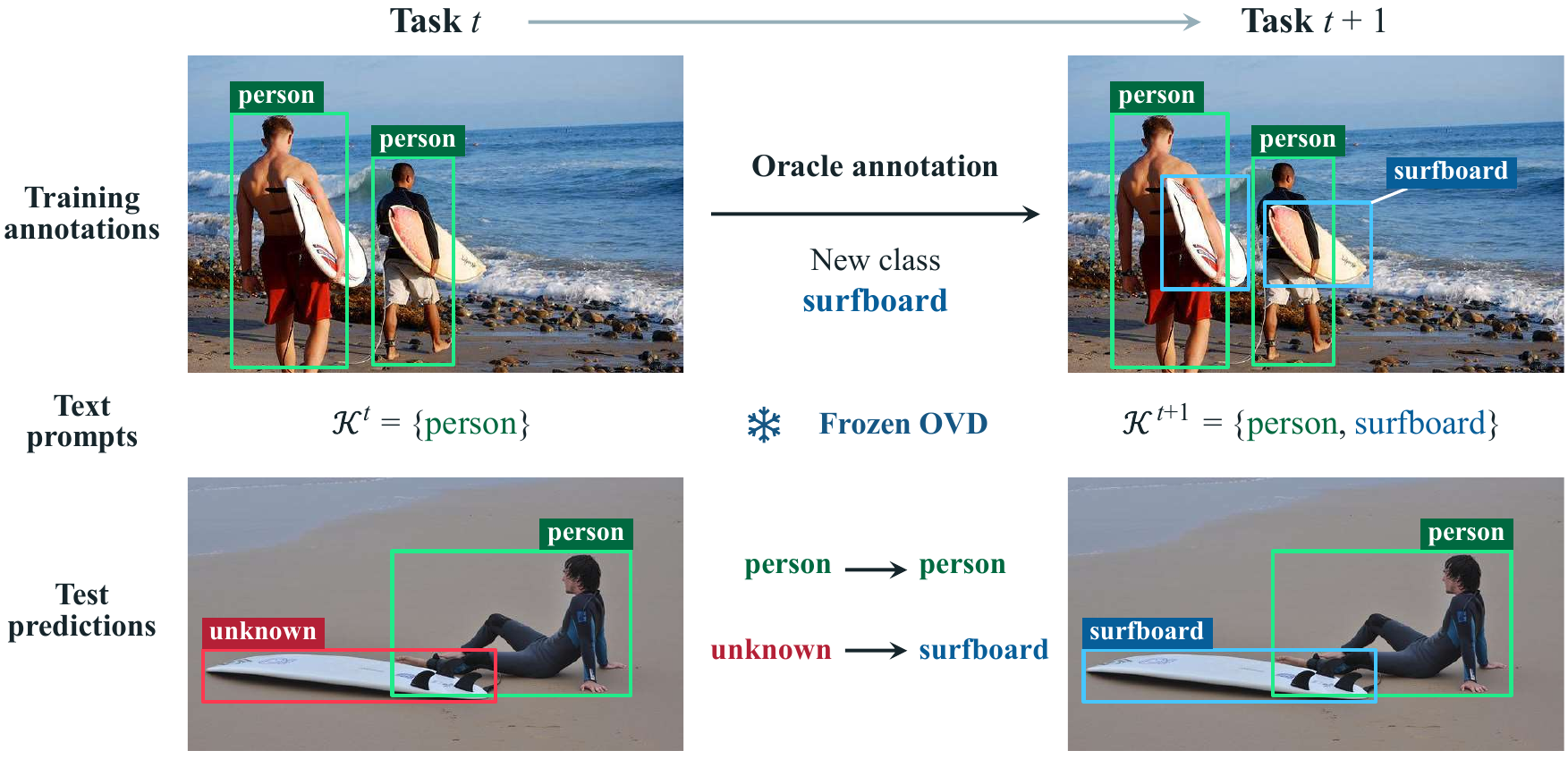}
  \caption{\textbf{Vocabulary expansion in OWOD.} At task $t$, the training data label only \emph{person} (green). The detector must localize the surfboard as \emph{unknown} (red). Once the training annotations and prompts include \emph{surfboard} (blue), the same frozen OVD can assign both class names at task $t+1$.}
  \label{fig:owod_protocol}
\end{figure}

\section{Problem Definition}
\label{sec:problem}
At task $t$, the known classes $\mathcal{K}^t$ have names in the prompt vocabulary, whereas the unknown classes $\mathcal{U}^t$ do not. The detector must localize objects from both sets, classify known instances by name, and assign the common label \emph{unknown} to other object instances~\cite{joseph2021towards,zhao2023revisiting}. We define novelty relative to the current task vocabulary. Some unknown classes may have appeared in the pretraining data.

After task $t$, an oracle annotates instances of a subset $\Delta\mathcal{U}^t\subseteq\mathcal{U}^t$ in the training data. The vocabulary expands to $\mathcal{K}^{t+1}=\mathcal{K}^t\cup\Delta\mathcal{U}^t$. In Fig.~\ref{fig:owod_protocol}, the detector must first separate a surfboard from the background without a corresponding prompt. At the next task, the new prompt allows it to name the surfboard while retaining the existing \emph{person} prompt. We keep the OVD parameters fixed and update the objectness model as the vocabulary grows.

\section{Methodology}
\label{sec:methodology}

\begin{figure*}[!t]
  \centering
  \includegraphics[width=\linewidth]{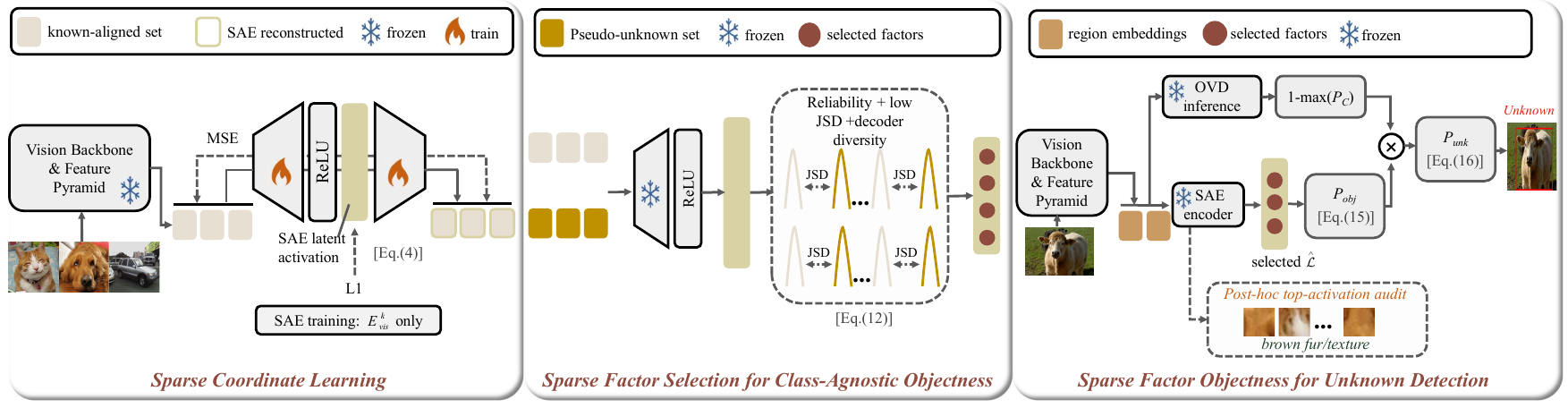}
\caption{\textbf{Overview of SAE-OVOW.} Left, the SAE reconstructs region embeddings matched to known objects. Center, the full dictionary guides candidate mining. We compare factor responses on matched and mined regions and select complementary directions. Right, the selected responses and known-class uncertainty determine the unknown score. Only the SAE is trained, and the OVD remains frozen.}
  \label{fig:sae_ovow}
\end{figure*}

Fig.~\ref{fig:sae_ovow} shows how SAE-OVOW estimates objectness from a frozen detector. During training, we learn a sparse dictionary from proposals matched to known objects. We use all active factors to mine potential unknown regions, then compare their responses with those on matched regions to select a subset of factors. At inference, only active factors in this subset contribute to objectness. Combining objectness with known-class uncertainty gives each proposal an unknown score alongside its original class scores.

\subsection{Sparse Coordinate Learning}
\label{sec:sparse_latent_decomposition}

\noindent\textbf{Matching proposals to known objects.} For proposal $i$ in training image $I$, the OVD produces an embedding $e_i\in\mathbb R^d$, an anchor center $x_i$, a box $b_i$, and scores $p_{ic}$ for the known classes $c\in\mathcal K^t$. Let $E_C$ denote their text embeddings and $Y_I$ the annotations for $I$. Following OW-OVD~\cite{xi2025owovd}, we use the alignment score $S_i=S(E_C,e_i,Y_I)$ to assess agreement with the annotated objects in both location and class~\cite{feng2021tood}. This notation leaves the predicted box and class scores implicit. We retain proposals with $S_i>\alpha$ and pool their embeddings with those collected in earlier tasks,
\begin{equation}
E_{\mathrm{vis}}^k=E_{\mathrm{prev}}^k\cup\{e_i\mid S_i>\alpha\}.
\label{eq:positive_embeddings}
\end{equation}
We call this collection the known-aligned set. At the first task, $E_{\mathrm{prev}}^k=\emptyset$. Later tasks reuse stored embeddings of previously matched proposals.

\par\smallskip
\noindent\textbf{Learning a sparse dictionary.} The SAE maps a $d$-di\-men\-sion\-al region embedding to an overcomplete representation with $d_{\mathrm{SAE}}>d$ factors. Sparsity encourages each region to activate only a few factors, allowing a visual pattern distributed across several input dimensions to contribute through a single coefficient. For $\mathbf z\in E_{\mathrm{vis}}^k$, the encoder computes
\begin{equation}
\mathbf{h}(\mathbf{z})
=
\mathrm{ReLU}(W_E^\top \mathbf{z}+\mathbf b_E),
\quad
\mathbf{h}(\mathbf{z})\in\mathbb{R}^{d_{\mathrm{SAE}}}.
\label{eq:sae_encoder}
\end{equation}
Here $W_E\in\mathbb R^{d\times d_{\mathrm{SAE}}}$ and $\mathbf b_E\in\mathbb R^{d_{\mathrm{SAE}}}$. Each positive coefficient $h_j(\mathbf z)$ weights column $j$ of the decoder dictionary $W_D$. The columns have unit norm, and their weighted sum reconstructs the input,
\begin{equation}
\hat{\mathbf{z}}
=
W_D \mathbf{h}(\mathbf{z}),
\quad
W_D\in\mathbb{R}^{d\times d_{\mathrm{SAE}}}.
\label{eq:sae_decoder}
\end{equation}
We train the SAE on $E_{\mathrm{vis}}^k$ by minimizing the reconstruction error with an $\ell_1$ penalty on the coefficients. The loss for one embedding is
\begin{equation}
\mathcal{L}_{\mathrm{SAE}}
=
\left\|
\hat{\mathbf{z}}-\mathbf{z}
\right\|_2^2
+
\lambda_{\mathrm{L1}}
\left\|
\mathbf{h}(\mathbf{z})
\right\|_1.
\label{eq:sae_loss}
\end{equation}
The penalty weight $\lambda_{\mathrm{L1}}$ controls the cost of activating factors. After training, we freeze the SAE for mining, selection, and inference within the current task.

\par\smallskip
\noindent\textbf{Mining potential unknown objects.} Unmatched proposals include both background and objects whose names are missing. Using every unmatched proposal as a comparison could favor common background patterns. We therefore mine a smaller set before choosing factors. For proposal $i$, we apply the sigmoid to every positive coefficient in the full dictionary and take a softmax-weighted average of the resulting values. This gives $P_{\mathrm{obj},i}^{\mathrm{all}}$, which is zero when no factor is active.

Algorithm~\ref{alg:mining} ranks boxes by $m_i=P_{\mathrm{obj},i}^{\mathrm{all}}(1-\max_{c\in\mathcal K^t}p_{ic})$. We apply class-agnostic nonmaximum suppression (NMS), discard boxes covering more than $20\%$ of the image, and filter out boxes overlapping confident detections of previously known classes. We retain up to three of the remaining boxes per training image in descending order of $m_i$.

The limit applies to boxes used for mining. Each box can contain several anchor centers. We set $\mathcal M(e_i,I)=1$ when $x_i$ falls inside a retained box and outside every annotated box, and set it to zero otherwise. The comparison set contains all unmatched embeddings that pass this spatial test,
\begin{equation}
E_{\mathrm{vis}}^o=\{e_i\mid S_i\leq\alpha,\ \mathcal M(e_i,I)=1\}.
\label{eq:mined_embeddings}
\end{equation}
We use $E_{\mathrm{vis}}^o$ only for factor selection. It can still contain background and missed known objects. Since the same dictionary guides mining and selection, agreement between the two sets is a selection criterion whose usefulness we evaluate separately on labeled test objects.

\begin{algorithm}[!t]
\caption{Pseudo-Unknown Region Mining}
\label{alg:mining}
\begin{steps}
\REQUIRE Task $t$, training pairs $(I,Y_I)$, frozen OVD, known classes $\mathcal K^t$ with text embeddings $E_C$, previous classes $\mathcal K^{t-1}$ ($\mathcal K^0=\varnothing$), previous known-aligned set $E_{\mathrm{prev}}^k$ (empty for $t=1$), threshold $\alpha$
\ENSURE Known-aligned set $E_{\mathrm{vis}}^k$, trained SAE, pseudo-unknown set $E_{\mathrm{vis}}^o$
\alghead{Learn the dictionary from known objects}
\STATE For each training proposal $i$, obtain $(e_i,x_i,b_i,\{p_{ic}\}_{c\in\mathcal K^t})$ and compute $S_i=S(E_C,e_i,Y_I)$
\STATE $E_{\mathrm{vis}}^k\leftarrow E_{\mathrm{prev}}^k\cup\{e_i:S_i>\alpha\}$, \quad $E_{\mathrm{vis}}^o\leftarrow\emptyset$
\STATE Train the SAE on $E_{\mathrm{vis}}^k$ using Eq.~(\ref{eq:sae_loss}) and freeze its parameters
\alghead{Mine regions before factor selection}
\FOR{each training image $I$}
    \STATE For each proposal $i$, find $\mathcal A_i^{\mathrm{all}}=\{j:1\leq j\leq d_{\mathrm{SAE}},\,h_j(e_i)>0\}$
    \STATE Pool $\sigma(h_j(e_i))$ over $\mathcal A_i^{\mathrm{all}}$ with softmax weights to obtain $P_{\mathrm{obj},i}^{\mathrm{all}}$ (zero if empty)
    \STATE $m_i\leftarrow P_{\mathrm{obj},i}^{\mathrm{all}}\bigl(1-\max_{c\in\mathcal K^t}p_{ic}\bigr)$
    \STATE Apply class-agnostic NMS (IoU $0.7$) to boxes of positive width and height in descending order of $m_i$
    \STATE $\mathcal B_{\mathrm{cand}}\leftarrow$ surviving boxes covering at most $20\%$ of $I$
    \IF{$t>1$}
        \STATE $\mathcal B_{\mathrm{prev}}\leftarrow$ detections for $\mathcal K^{t-1}$ in $I$ with confidence $\geq 0.3$
        \STATE Remove $b\in\mathcal B_{\mathrm{cand}}$ if $\mathrm{IoU}(b,b')\geq 0.3$ for any $b'\in\mathcal B_{\mathrm{prev}}$
    \ENDIF
    \STATE $\mathcal B_{\mathrm{unk}}\leftarrow$ up to three boxes in $\mathcal B_{\mathrm{cand}}$ with the largest $m_i$
    \STATE Set $\mathcal M(e_i,I)=1$ if $x_i$ lies inside any box in $\mathcal B_{\mathrm{unk}}$ and outside all annotated boxes, and $0$ otherwise
    \STATE Add $\{e_i:S_i\leq\alpha,\ \mathcal M(e_i,I)=1\}$ to $E_{\mathrm{vis}}^o$
\ENDFOR
\RETURN $E_{\mathrm{vis}}^k$, trained SAE, $E_{\mathrm{vis}}^o$
\end{steps}
\end{algorithm}

\subsection{Sparse Factor Selection for Class-Agnostic Objectness}
\label{sec:transferable_factor_selection}

\noindent\textbf{Comparing response distributions.} A factor specific to a known class may respond strongly on matched objects but rarely on mined candidates. A factor shared by both groups may have similar response distributions. Comparing only the means would conflate occasional strong responses with frequent weak ones. We therefore adapt the distributional comparison in OW-OVD~\cite{xi2025owovd} to individual SAE factors.

Let $g\in\{k,o\}$ index the matched and mined sets. For factor $i$, we apply the sigmoid $\sigma$ to its encoder response before rectification,
\begin{equation}
q_i^g(e)=\sigma\!\left([W_E^\top e+\mathbf b_E]_i\right),\quad e\in E_{\mathrm{vis}}^g.
\label{eq:latent_activation_values}
\end{equation}

This transformation retains differences among negative inputs that ReLU maps to zero. For each factor we use common bins for both sets and normalize the histograms separately so that each sums to one. Let $D_i^k$ and $D_i^o$ denote the histograms and $M_i=(D_i^k+D_i^o)/2$ their midpoint. We compute JSD as
\begin{equation}
J_i=\mathrm{JSD}(D_i^k,D_i^o)
=\tfrac{1}{2}\sum_{g\in\{k,o\}}\mathrm{KL}(D_i^g\|M_i).
\label{eq:jsd_score}
\end{equation}

Here $\mathrm{KL}$ denotes the Kullback--Leibler divergence. A small $J_i$ indicates similar marginal responses across the two sets. It does not establish that every category activates the factor equally often.

\smallskip
\noindent\textbf{Checking activation reliability.} A factor can have low JSD simply because its inputs are negative in both groups. Such a factor never contributes to the reconstruction. We therefore measure the frequency and strength of positive coefficients after ReLU.

Let $\mathcal P_i^g=\{e\in E_{\mathrm{vis}}^g\mid h_i(e)>0\}$ collect the regions that activate factor $i$ in group $g$. Its activation frequency is
\begin{equation}
f_i^g=\frac{|\mathcal P_i^g|}{|E_{\mathrm{vis}}^g|}.
\label{eq:activation_frequency}
\end{equation}

A factor can also activate frequently but contribute very little each time. We thus average the positive coefficients to obtain the activation strength
\begin{equation}
\mu_i^g=\frac{\sum_{e\in\mathcal P_i^g}h_i(e)}{|\mathcal P_i^g|+\epsilon},
\label{eq:activation_strength}
\end{equation}
where $\epsilon$ prevents division by zero. We add a factor to the candidate set $\mathcal C$ if its frequency and strength satisfy
\begin{equation}
\sqrt{f_i^{k}f_i^{o}} \geq \tau_f,
\quad
\sqrt{\mu_i^{k}\mu_i^{o}} \geq \tau_{\mu}.
\label{eq:activation_reliability}
\end{equation}
These geometric means require support in both sets when the thresholds are positive. A factor that never activates on mined regions then fails the frequency test regardless of its response on known objects.

\begin{algorithm}[!t]
\caption{Sparse Factor Selection}
\label{alg:transferable_latent_selection}
\begin{steps}
\REQUIRE Known-aligned embeddings $E_{\mathrm{vis}}^{k}$, mined pseudo-unknown embeddings $E_{\mathrm{vis}}^{o}$;
SAE encoder $(W_E,\mathbf b_E)$ and decoder dictionary $W_D$; thresholds $\tau_f,\tau_\mu$;
selection weight $\beta$ and factor budget $k$
\ENSURE Selected factor set $\hat{\mathcal L}$ of size at most $k$
\STATE $\mathcal C \leftarrow \emptyset$, $\hat{\mathcal L} \leftarrow \emptyset$
\FOR{each SAE factor $l_i$}
    \STATE Compute bounded responses $q_i^{k}$ on $E_{\mathrm{vis}}^{k}$ and $q_i^{o}$ on $E_{\mathrm{vis}}^{o}$
    \STATE Estimate normalized histogram distributions $D_i^{k}$ and $D_i^{o}$
    \STATE Compute $J_i$ from the two histograms using Eq.~(\ref{eq:jsd_score})
    \STATE Compute frequencies $f_i^{k}, f_i^{o}$ and mean strengths $\mu_i^{k}, \mu_i^{o}$
    \IF{$\sqrt{f_i^{k}f_i^{o}} \ge \tau_f$ and $\sqrt{\mu_i^{k}\mu_i^{o}} \ge \tau_\mu$}
        \STATE $\mathcal C \leftarrow \mathcal C \cup \{l_i\}$
    \ENDIF
\ENDFOR
\WHILE{$|\hat{\mathcal L}| < k$ and $\mathcal C \setminus \hat{\mathcal L} \ne \emptyset$}
    \FOR{each $l_i \in \mathcal C \setminus \hat{\mathcal L}$}
        \STATE Compute $\mathcal R(l_i,\hat{\mathcal L})$ by Eq.~(\ref{eq:redundancy_penalty}), using zero for the empty set
        \STATE $s_i \leftarrow \beta J_i + (1-\beta)\mathcal R(l_i,\hat{\mathcal L})$
    \ENDFOR
    \STATE $l^\star \leftarrow \arg\min_{l_i \in \mathcal C \setminus \hat{\mathcal L}} s_i$
    \STATE $\hat{\mathcal L} \leftarrow \hat{\mathcal L} \cup \{l^\star\}$
\ENDWHILE
\RETURN $\hat{\mathcal L}$
\end{steps}
\end{algorithm}

\smallskip

\noindent\textbf{Selecting complementary directions.} Several reliable factors with low JSD may contribute nearly parallel components to the reconstruction. To avoid spending the factor budget on similar directions, we adapt the redundancy penalty of OW-OVD~\cite{xi2025owovd} to the SAE decoder. Let $l_i$ denote factor $i$ and $l_i^{\mathrm{dec}}$ its column in $W_D$. We compare this column with those of the factors already in $\hat{\mathcal L}$,
\begin{equation}
\mathcal R(l_i,\hat{\mathcal L})=
\frac{1}{|\hat{\mathcal L}|}\sum_{l_j\in\hat{\mathcal L}}
\sigma\!\left(\cos(l_i^{\mathrm{dec}},l_j^{\mathrm{dec}})\right).
\label{eq:redundancy_penalty}
\end{equation}

We set $\mathcal R(l_i,\varnothing)=0$. For $\beta>0$, the first choice thus minimizes JSD. At each step, Algorithm~\ref{alg:transferable_latent_selection} selects
\begin{equation}
l^\star=\operatorname*{argmin}_{l_i\in\mathcal C\setminus\hat{\mathcal L}}
\left[\beta J_i+(1-\beta)\mathcal R(l_i,\hat{\mathcal L})\right].
\label{eq:transferable_latent_selection}
\end{equation}

Increasing $\beta\in[0,1]$ gives more weight to distributional similarity. With equal JSD and $\beta<1$, we prefer the factor with lower average similarity to the selected directions. We add $l^\star$ to $\hat{\mathcal L}$ and update the redundancy penalties while keeping the histograms fixed. Selection stops after $k$ steps or when no eligible factor remains.

\begin{table*}[!t]
\centering
\caption{Class splits and dataset statistics for M-OWODB and S-OWODB. M-OWODB introduces the PASCAL VOC classes first. S-OWODB assigns each COCO superclass to a single task.}
\label{tab:owodb_split}

\fontsize{8}{9.4}\selectfont
\setlength{\tabcolsep}{2pt}
\renewcommand{\arraystretch}{1.27}

\begin{tabular*}{\linewidth}{@{\extracolsep{\fill}}l|cccc|cccc@{}}
\toprule
\textbf{Benchmarks}
& \multicolumn{4}{c|}{\textbf{M-OWODB}}
& \multicolumn{4}{c@{}}{\textbf{S-OWODB}} \\
\midrule

\textbf{Task IDs}
& Task 1 & Task 2 & Task 3 & Task 4
& Task 1 & Task 2 & Task 3 & Task 4 \\
\midrule

\textbf{Semantic Split}
& \makecell{VOC\\[1pt]Classes}
& \makecell{Outdoor, Accessories,\\[1pt]Appliances, Truck}
& \makecell{Sports,\\[1pt]Food}
& \makecell{Electronic, Indoor,\\[1pt]Kitchen, Furniture}
& \makecell{Animals, Person,\\[1pt]Vehicles}
& \makecell{Appliances, Accessories,\\[1pt]Outdoor, Furniture}
& \makecell{Sports,\\[1pt]Food}
& \makecell{Electronic, Indoor,\\[1pt]Kitchen} \\
\midrule

\# new classes & 20 & 20 & 20 & 20 & 19 & 21 & 20 & 20 \\
\# train images
& 16,551 & 45,520 & 39,402 & 40,260
& 89,490 & 55,870 & 39,402 & 38,903 \\

\# test images
& 4,952 & 1,914 & 1,642 & 1,738
& 3,793 & 2,351 & 1,642 & 1,691 \\

\# train instances
& 47,223 & 113,741 & 114,452 & 138,996
& 421,243 & 163,512 & 114,452 & 160,794 \\

\# test instances
& 14,976 & 4,966 & 4,826 & 6,039
& 17,786 & 7,159 & 4,826 & 7,010 \\

\bottomrule
\end{tabular*}
\end{table*}

\subsection{Sparse Factor Objectness for Unknown Detection}
\label{sec:factor_unknown_scoring}

\noindent\textbf{Scoring a proposal.} The classification head and the SAE encoder share the region embedding $e_{\mathrm{vis}}$. With $K=|\mathcal K^t|$ prompts, the frozen head returns
\begin{equation}
P_C = h_{\mathrm{cls}}(e_{\mathrm{vis}}, E_C),
    \qquad
    P_C = \{p_1, \ldots, p_K\}.
\label{eq:known_class_scores}
\end{equation}
For the same proposal, Eq.~(\ref{eq:sae_encoder}) gives the coefficients of the SAE. We keep the indices of the selected factors with positive coefficients,
\begin{equation}
\mathcal A=\{j\mid l_j\in\hat{\mathcal L},\ h_j(e_{\mathrm{vis}})>0\}.
\label{eq:sae_latent_activation}
\end{equation}
We discard zero coefficients before applying the sigmoid because $\sigma(0)=0.5$. Otherwise, inactive factors would contribute a positive score.

For each $j\in\mathcal A$, let $v_j=\sigma(h_j(e_{\mathrm{vis}}))$. We define \emph{sparse factor objectness} as the softmax-weighted average of these responses,
\begin{equation}
P_{\mathrm{obj}}=
\begin{cases}
\displaystyle\frac{\sum_{j\in\mathcal A}v_j\exp(v_j)}
{\sum_{j\in\mathcal A}\exp(v_j)}, & \mathcal A\ne\varnothing,\\[6pt]
0, & \mathcal A=\varnothing.
\end{cases}
\label{eq:sparse_factor_objectness}
\end{equation}
The weights sum to one, so several equal responses yield the same score as a single response of that strength. Since \mbox{$0.5<v_j<1$}, a proposal with any active selected factor receives \mbox{$0.5<P_{\mathrm{obj}}<1$}. A proposal with none receives zero. The score thus combines a binary activation test with a ranking among proposals that pass it.

\smallskip
\noindent\textbf{Combining objectness with uncertainty.} Known and unknown objects can both activate the selected factors. We retain the known-class suppression term of OW-OVD~\cite{xi2025owovd} and apply it directly to sparse factor objectness,
\begin{equation}
P_{\mathrm{unk}} = P_{\mathrm{obj}} \cdot (1-\max(P_C)).
\label{eq:unknown_score}
\end{equation}

We use $P_{\mathrm{unk}}$ as a detection score, without assuming probability calibration. In Fig.~\ref{fig:motivation}, a strong match to \emph{airplane} suppresses the unknown score. If the palm tree and the sky have equally weak matches, their relative ranking depends on objectness. A patch of sky that activates no selected factor receives zero, while background that activates a selected factor can still yield a false positive.\par

Algorithm~\ref{alg:unknown_scoring} returns both scores for each proposal. The known scores remain unchanged, but joint postprocessing can retain different known detections when the unknown scores change. At the next task, we add the new class prompts, retrain the SAE on the accumulated matched embeddings, and repeat mining and selection. The detector and existing class embeddings remain fixed.

\begin{algorithm}[!t]
\caption{Sparse Factor Objectness for Unknown Detection}
\label{alg:unknown_scoring}
\begin{steps}
\REQUIRE Candidate region embedding $e_{\mathrm{vis}}$; known text embeddings $E_C$;
SAE encoder $(W_E,\mathbf b_E)$; selected direction set $\hat{\mathcal L}$ with $|\hat{\mathcal L}|\leq k$
\ENSURE Known-class scores $P_C$ and unknown score $P_{\mathrm{unk}}$
\STATE Compute known-class scores $P_C = h_{\mathrm{cls}}(e_{\mathrm{vis}}, E_C)$
\STATE Encode $e_{\mathrm{vis}}$ using Eq.~(\ref{eq:sae_encoder})
\STATE Find active selected factors $\mathcal A$ using Eq.~(\ref{eq:sae_latent_activation})
\STATE Pool their responses using Eq.~(\ref{eq:sparse_factor_objectness}), with $P_{\mathrm{obj}}=0$ if $\mathcal A$ is empty
\STATE Compute known-class uncertainty $P_{\mathrm{unc}} = 1 - \max(P_C)$
\STATE $P_{\mathrm{unk}} \leftarrow P_{\mathrm{obj}} \cdot P_{\mathrm{unc}}$
\RETURN $P_C, P_{\mathrm{unk}}$
\end{steps}
\end{algorithm}

\section{Experiments}
\label{sec:experiments}
\subsection{Experimental Setup}
\label{sec:setup}

\begin{table*}[t]
\centering
\caption{Open-world detection on M-OWODB and S-OWODB. Prev., Curr., and Both denote mAP for previous, new, and all known classes. Yellow columns show U-Recall. Task~4 has no unknown benchmark classes. Bold marks the highest reported value per column and benchmark. We retain published aggregates for external baselines. OW-OVD$^{*}$~\cite{xi2025owovd} uses the same frozen YOLO-World-XL and fixed class embeddings as SAE-OVOW.}
\label{tab:overall}
\footnotesize
\setlength{\tabcolsep}{6.48pt}
\renewcommand{\arraystretch}{1.03}
\resizebox{\linewidth}{!}{\begin{tabular}{l | >{\columncolor{urecallshade}}c c | >{\columncolor{urecallshade}}c c c c | >{\columncolor{urecallshade}}c c c c | c c c}
\toprule
\textbf{Task} & \multicolumn{2}{c|}{\textbf{Task 1}} & \multicolumn{4}{c|}{\textbf{Task 2}} & \multicolumn{4}{c|}{\textbf{Task 3}} & \multicolumn{3}{c}{\textbf{Task 4}} \\
\midrule
 & \cellcolor{urecallhead}\textbf{U-Recall} & \cellcolor{metricblue}mAP ($\uparrow$) & \cellcolor{urecallhead}\textbf{U-Recall} & \multicolumn{3}{>{\columncolor{metricblue}}c|}{mAP($\uparrow$)} & \cellcolor{urecallhead}\textbf{U-Recall} & \multicolumn{3}{>{\columncolor{metricblue}}c|}{mAP($\uparrow$)} & \multicolumn{3}{>{\columncolor{metricblue}}c}{mAP($\uparrow$)} \\
\multirow{-2}{*}{Method} & \cellcolor{urecallhead}$(\uparrow)$ & Curr. & \cellcolor{urecallhead}$(\uparrow)$ & Prev. & Curr. & Both & \cellcolor{urecallhead}$(\uparrow)$ & Prev. & Curr. & Both & Prev. & Curr. & Both \\
\midrule
\multicolumn{14}{c}{\textit{M-OWODB}}\\\midrule
PROB~\cite{zohar2023prob} & 19.4 & 59.5 & 17.4 & 55.7 & 32.2 & 44.0 & 19.6 & 43.0 & 22.2 & 36.0 & 35.7 & 18.9 & 31.5 \\
OrthogonalDet~\cite{sun2024orthogonality} & 24.6 & 61.3 & 26.3 & 55.5 & 38.5 & 47.0 & 29.1 & 46.7 & 30.6 & 41.3 & 42.4 & 24.3 & 37.9 \\
SKDF~\cite{ma2025skdf} & 39.0 & 56.8 & 36.7 & 52.3 & 28.3 & 40.3 & 36.1 & 36.9 & 16.4 & 30.1 & 31.0 & 14.7 & 26.9 \\
OWOBJ~\cite{zhang2025open} & 23.6 & 61.4 & 23.8 & 58.4 & 34.4 & 45.7 & 25.1 & 44.8 & 27.8 & 38.8 & 36.4 & 20.7 & 32.0 \\
CROWD~\cite{majee2025looking} & 57.9 & 61.7 & 53.6 & 56.7 & 38.9 & 47.8 & 69.6 & 48.0 & 31.4 & 42.5 & 42.9 & 25.4 & 38.5 \\
IPOW~\cite{lv2026knowing} & 50.1 & 62.4 & 41.9 & 61.7 & 43.6 & 52.7 & 46.3 & 49.7 & 35.5 & 45.0 & 46.7 & 28.6 & 42.2 \\
COBRA~\cite{pan2026learning} & 40.1 & 62.0 & 38.6 & 59.2 & 41.7 & 50.5 & 36.7 & 48.2 & 32.4 & 42.9 & 43.3 & 25.2 & 38.8 \\
ENC-DETR~\cite{xia2026evidential} & 20.2 & 61.0 & 17.6 & 58.9 & 38.0 & 48.5 & 20.5 & 44.5 & 26.0 & 38.4 & 38.2 & 21.7 & 34.1 \\
DEUS~\cite{heo2026detecting} & 65.1 & 66.2 & 66.2 & 61.0 & 45.7 & 53.3 & 69.0 & 53.4 & 43.3 & 50.1 & 50.5 & 32.8 & 46.0 \\
OW-OVD$^{*}$~\cite{xi2025owovd} & 47.2 & 61.2 & 50.9 & 65.5 & \textbf{47.7} & 56.6 & 50.9 & 52.5 & 30.5 & 45.2 & 47.2 & 25.0 & 41.7 \\
\midrule
\textbf{SAE-OVOW} & \cellcolor{urecallshade}\textbf{66.0} & \textbf{66.6} & \cellcolor{urecallshade}\textbf{66.7} & \textbf{67.8} & 46.3 & \textbf{57.0} & \cellcolor{urecallshade}\textbf{71.0} & \textbf{54.5} & \textbf{44.9} & \textbf{51.3} & \textbf{51.3} & \textbf{32.9} & \textbf{46.7} \\
\midrule
\multicolumn{14}{c}{\textit{S-OWODB}}\\\midrule
PROB~\cite{zohar2023prob} & 17.6 & 73.4 & 22.3 & 66.3 & 36.0 & 50.4 & 24.8 & 47.8 & 30.4 & 42.0 & 42.6 & 31.7 & 39.9 \\
OrthogonalDet~\cite{sun2024orthogonality} & 24.6 & 71.6 & 27.9 & 64.0 & 39.9 & 51.3 & 31.9 & 52.1 & 42.2 & 48.8 & 48.7 & 38.8 & 46.2 \\
SKDF~\cite{ma2025skdf} & 60.9 & 69.4 & 60.0 & 63.8 & 26.9 & 44.4 & 58.6 & 46.2 & 28.0 & 40.1 & 41.8 & 29.6 & 38.7 \\
CROWD~\cite{majee2025looking} & 50.5 & 73.5 & 41.7 & 64.9 & 41.2 & 53.1 & 49.6 & 54.7 & 42.1 & 48.4 & 49.8 & 43.0 & 46.4 \\
IPOW~\cite{lv2026knowing} & 34.7 & 73.6 & 32.6 & 67.9 & 42.3 & 55.1 & 44.3 & 56.3 & 44.6 & 50.5 & 50.2 & 44.6 & 47.4 \\
COBRA~\cite{pan2026learning} & 52.2 & 70.9 & 55.8 & 66.5 & \textbf{53.2} & 59.6 & 51.0 & 56.8 & \textbf{53.5} & 55.7 & 51.7 & \textbf{52.3} & 51.8 \\
ENC-DETR~\cite{xia2026evidential} & 18.7 & \textbf{74.5} & 19.3 & 69.0 & 44.7 & 56.2 & 24.5 & 51.5 & 38.2 & 47.1 & 47.8 & 41.0 & 46.1 \\
DEUS~\cite{heo2026detecting} & 68.7 & 71.6 & 62.9 & 63.5 & 43.0 & 52.7 & 60.7 & 53.6 & 45.4 & 50.9 & 50.7 & 42.8 & 48.8 \\
OW-OVD$^{*}$~\cite{xi2025owovd} & 62.7 & 71.2 & 69.2 & 71.3 & 49.1 & 59.6 & 60.3 & 57.8 & 48.6 & 54.7 & 57.3 & 49.7 & 55.4 \\
\midrule
\textbf{SAE-OVOW} & \cellcolor{urecallshade}\textbf{70.8} & 72.9 & \cellcolor{urecallshade} \textbf{75.6} & \textbf{72.6} & 49.3 & \textbf{60.4} & \cellcolor{urecallshade}\textbf{61.4} & \textbf{59.8} & 48.9 & \textbf{56.1} & \textbf{57.7} & 52.2 & \textbf{56.3}\\
\bottomrule
\end{tabular}}
\end{table*}

\begin{table*}[t]
\centering
\caption{Unknown discovery and confusion on M-OWODB. U-Recall measures discovery, WI measures the relative effect on known-class precision, and A-OSE counts unknown objects assigned to known classes. Bold marks the best result per column. ENC-DETR uses a training IoU threshold of 0.6.}
\label{tab:conf}
\footnotesize
\setlength{\tabcolsep}{8.22pt}
\renewcommand{\arraystretch}{1.02}
\resizebox{\linewidth}{!}{\begin{tabular}{l|>{\columncolor{urecallshade}}c c c|>{\columncolor{urecallshade}}c c c|>{\columncolor{urecallshade}}c c c}
\toprule
\textbf{M-OWODB}
& \multicolumn{3}{c|}{\textbf{Task 1}}
& \multicolumn{3}{c|}{\textbf{Task 2}}
& \multicolumn{3}{c}{\textbf{Task 3}} \\
\cmidrule(lr){2-4} \cmidrule(lr){5-7} \cmidrule(lr){8-10}
\textbf{Method}
& \cellcolor{urecallhead}\textbf{U-Recall ($\uparrow$)} & \cellcolor{metricblue}WI ($\downarrow$) & \cellcolor{metricblue}A-OSE ($\downarrow$)
& \cellcolor{urecallhead}\textbf{U-Recall ($\uparrow$)} & \cellcolor{metricblue}WI ($\downarrow$) & \cellcolor{metricblue}A-OSE ($\downarrow$)
& \cellcolor{urecallhead}\textbf{U-Recall ($\uparrow$)} & \cellcolor{metricblue}WI ($\downarrow$) & \cellcolor{metricblue}A-OSE ($\downarrow$) \\
\midrule
ORE~\cite{joseph2021towards} & 4.9 & 0.0621 & 10459 & 2.9 & 0.0282 & 10445 & 3.9 & 0.0211 & 7990 \\
PROB~\cite{zohar2023prob} & 19.4 & 0.0569 & 5195 & 17.4 & 0.0344 & 6452 & 19.6 & 0.0151 & 2641 \\
RandBox~\cite{wang2023random} & 10.6 & 0.0240 & 4498 & 6.3 & 0.0078 & 1880 & 7.8 & 0.0054 & 1452 \\
OrthogonalDet~\cite{sun2024orthogonality} & 24.6 & 0.0299 & 4148 & 26.3 & 0.0099 & 1791 & 29.1 & 0.0077 & 1345 \\
CROWD~\cite{majee2025looking} & 57.9 & 0.0380 & 3823 & 53.6 & 0.0101 & 1508 & 69.6 & 0.0066 & 1266 \\
IPOW~\cite{lv2026knowing} & 50.1 & 0.0369 & 3648 & 41.9 & 0.0098 & 1460 & 46.3 & 0.0062 & 1126 \\
COBRA~\cite{pan2026learning} & 40.1 & 0.0422 & 3448 & 38.6 & 0.0202 & 2975 & 36.7 & 0.0191 & 2462 \\
ENC-DETR~\cite{xia2026evidential} & 20.2 & 0.0300 & 10332 & 17.6 & 0.0278 & 12826 & 20.5 & 0.0188 & 7315 \\
\midrule
\textbf{SAE-OVOW}
& \cellcolor{urecallshade}\textbf{66.0} & \textbf{0.0047} & \textbf{1531}
& \cellcolor{urecallshade}\textbf{66.7} & \textbf{0.0037} & \textbf{1164}
& \cellcolor{urecallshade}\textbf{71.0} & \textbf{0.0018} & \textbf{938} \\
\bottomrule
\end{tabular}}
\end{table*}

\noindent\textbf{Datasets.} We evaluate unknown discovery and incremental recognition on three OWOD benchmarks. Table~\ref{tab:owodb_split} summarizes the four tasks of M-OWODB and S-OWODB~\cite{joseph2021towards,gupta2022ow,zhao2023revisiting}. M-OWODB introduces the 20 PASCAL VOC classes first and adds 20 COCO classes at each subsequent task~\cite{everingham2010pascal,lin2014microsoft}. Related categories can enter the vocabulary at different tasks. S-OWODB uses COCO alone and assigns each superclass to a single task, reducing semantic overlap between successive class groups. Both benchmarks evaluate discovery in Tasks~1 to~3 and recognition in all four tasks. The driving benchmark nu-OWODB~\cite{li2024from} introduces vehicles, pedestrians, and obstacles in sequence. We also evaluate recognition after a single vocabulary expansion on PASCAL VOC 2007 under the $10{+}10$, $15{+}5$, and $19{+}1$ splits.

\par\smallskip
\noindent\textbf{Evaluation metrics.} We report mean average precision (mAP) at an intersection over union (IoU) of 0.5 for previous classes, newly introduced classes, and their union~\cite[Sec.~IV-A]{pan2026learning}. Unknown recall (U-Recall) measures the fraction of annotated unknown instances detected as unknown~\cite{gupta2022ow,zohar2023prob,sun2024orthogonality,ma2023cat}. To assess how the detector ranks unknown predictions, we also report average precision after pooling all unknown categories into one class (U-mAP) in the sensitivity analysis. We express recall and AP as percentages and their differences in percentage points.

Wilderness Impact (WI)~\cite{joseph2021towards} measures how much unknown objects affect precision on known classes,
\begin{equation}
\mathrm{WI}=\frac{P_{\mathcal K}}{P_{\mathcal K\cup\mathcal U}}-1,
\label{eq:wi}
\end{equation}
where $P_{\mathcal K}$ and $P_{\mathcal K\cup\mathcal U}$ denote precision on known classes in the absence and presence of unknown objects, respectively, at fixed recall $R=0.8$.

Absolute Open-Set Error (A-OSE)~\cite{joseph2021towards} counts unknown objects misclassified as known,
\begin{equation}
\mathrm{A\text{-}OSE}=\sum_{u\in\mathcal I_{\mathrm{unk}}^t}
\mathbb I\!\left(\hat y_u\in\mathcal K^t\right),
\label{eq:aose}
\end{equation}
where $\mathcal I_{\mathrm{unk}}^t$ indexes the unknown instances, $\hat y_u$ is the predicted label for instance $u$, and $\mathbb I(\cdot)$ is the indicator function. Lower values of both metrics indicate less confusion in this direction. Neither directly counts background regions predicted as unknown.

\par\smallskip
\noindent\textbf{Implementation details.}
We freeze YOLO-World-XL~\cite{cheng2024yolo} and the
embeddings of all existing classes.
At each task, we expand the vocabulary and train a new SAE
on the accumulated known-aligned set $E_{\mathrm{vis}}^{k}$.
We use a dictionary expansion ratio of $4\times$
($d=512$, $d_{\mathrm{SAE}}=2{,}048$).
Each SAE is trained for up to 10,000 steps using AdamW
with a batch size of 2,048 and zero weight decay.
The learning rate reaches $10^{-3}$ after 200 warmup steps
and follows a cosine decay schedule.
The $\ell_1$ regularization coefficient increases linearly
to 0.5 over the first 200 steps.
We apply ghost gradients with a coefficient of 0.5 to
factors inactive for 100 consecutive steps. At inference, known and unknown predictions are jointly
ranked and filtered by confidence.

We define SAE sparsity $s$ as the mean fraction of active
factors across $N$ training embeddings,
\begin{equation}
s = \frac{1}{N d_{\mathrm{SAE}}}
\sum_{n=1}^{N}
\sum_{j=1}^{d_{\mathrm{SAE}}}
\mathbb{I}[h_j(\mathbf{z}_n)>0].
\label{eq:sae_sparsity}
\end{equation}
We select the checkpoint whose sparsity is closest to
$0.5\%$, corresponding to approximately ten active factors
per embedding.
We set $\alpha=0.55$ on M-OWODB and $\alpha=0.75$ on
S-OWODB, with $k=100$, $\beta=0.6$, $\tau_f=10^{-7}$,
and $\tau_\mu=10^{-3}$.

For a controlled comparison, we reimplement
OW-OVD~\cite{xi2025owovd} using the same frozen detector,
fixed class embeddings, and postprocessing settings
as SAE-OVOW. We denote this variant by OW-OVD$^{*}$.

\subsection{Main Results}

\begin{table*}[t]
\centering
\caption{Detection on nu-OWODB. PK and CK denote mAP for previous and newly introduced classes. Both denotes the reported aggregate. Task~3 has no unknown benchmark classes. Bold marks the best U-Recall, WI, A-OSE, PK, and CK in each task.}
\label{tab:nu}
\footnotesize
\setlength{\tabcolsep}{4.98pt}
\renewcommand{\arraystretch}{.98}
\resizebox{\linewidth}{!}{\begin{tabular}{l|>{\columncolor{urecallshade}}c c c c|>{\columncolor{urecallshade}}c c c c c c|ccc}
\toprule
nu-OWODB
& \multicolumn{4}{c|}{Task 1}
& \multicolumn{6}{c|}{Task 2}
& \multicolumn{3}{c}{Task 3} \\
\midrule
\multirow{2}{*}{Methods}
& \cellcolor{urecallhead}\multirow{2}{*}{U-Recall ($\uparrow$)}
& \cellcolor{metricblue}\multirow{2}{*}{WI ($\downarrow$)}
& \cellcolor{metricblue}\multirow{2}{*}{A-OSE ($\downarrow$)}
& \multicolumn{1}{>{\columncolor{metricblue}}c|}{mAP ($\uparrow$)}
& \cellcolor{urecallhead}\multirow{2}{*}{U-Recall ($\uparrow$)}
& \cellcolor{metricblue}\multirow{2}{*}{WI ($\downarrow$)}
& \cellcolor{metricblue}\multirow{2}{*}{A-OSE ($\downarrow$)}
& \multicolumn{3}{>{\columncolor{metricblue}}c|}{mAP ($\uparrow$)}
& \multicolumn{3}{>{\columncolor{metricblue}}c}{mAP ($\uparrow$)} \\
\cmidrule(lr){5-5}
\cmidrule(lr){9-11}
\cmidrule(lr){12-14}
& & & & CK
& & & & PK & CK & Both
& PK & CK & Both \\
\midrule
YOLO-UniOW-S~\cite{liu2024yolouniow}
& 37.5 & 0.0137 & 1658 & 21.5
& 30.0 & 0.0074 & 1265 & 21.5 & 9.8 & 16.7
& 16.7 & 15.6 & 16.4 \\
YOLO-UniOW-M~\cite{liu2024yolouniow}
& 41.8 & 0.0147 & 1722 & 24.8
& 35.4 & 0.0067 & 1156 & 24.8 & 13.1 & 20.0
& 20.0 & 18.4 & 19.6 \\
OVOW~\cite{li2024from}
& \textbf{45.5} & 0.0185 & 1724 & \textbf{28.1}
& 40.8 & 0.0106 & 1703 & 27.8 & 15.5 & 22.8
& \textbf{23.8} & 25.3 & 24.2 \\
\midrule
\textbf{SAE-OVOW}
& 41.1 & \textbf{0.0008} & \textbf{215} & 22.1
& \textbf{43.8} & \textbf{0.0004} & \textbf{151} & \textbf{28.3} & \textbf{16.3} & 23.4
& \textbf{23.6} & \textbf{26.9} & \textbf{24.5} \\
\bottomrule
\end{tabular}}
\end{table*}

\begin{table*}[t]
\centering
\caption{Incremental detection on PASCAL VOC 2007 after one vocabulary update. Gray cells identify new classes. Each row gives per-class AP and reported mAP. GT is a supervised reference trained with ground-truth labels. OrthogonalDet results are from the comparison in CROWD~\cite{majee2025looking}.}
\label{tab:voc}
\footnotesize
\setlength{\tabcolsep}{2.93pt}
\renewcommand{\arraystretch}{.97}
\resizebox{\linewidth}{!}{\begin{tabular}{l*{21}{c}}
\toprule
\textbf{10 + 10} & aero & cycle & bird & boat & bottle & bus & car & cat & chair & cow & table & dog & horse & bike & person & plant & sheep & sofa & train & tv & mAP \\
\midrule
ORE~\cite{joseph2021towards} & 63.5 & 70.9 & 58.9 & 42.9 & 34.1 & 76.2 & 80.7 & 76.3 & 34.1 & 66.1 & \incell{56.1} & \incell{70.4} & \incell{80.2} & \incell{72.3} & \incell{81.8} & \incell{42.7} & \incell{71.6} & \incell{68.1} & \incell{77.0} & \incell{67.7} & 64.5 \\
PROB~\cite{zohar2023prob} & 70.4 & 75.4 & 67.3 & 48.1 & 55.9 & 73.5 & 78.5 & 75.4 & 42.8 & 72.2 & \incell{64.2} & \incell{73.8} & \incell{76.0} & \incell{74.8} & \incell{75.3} & \incell{40.2} & \incell{66.2} & \incell{73.3} & \incell{64.4} & \incell{64.0} & 66.5 \\
OrthogonalDet~\cite{sun2024orthogonality} & 82.9 & 80.1 & 75.8 & 64.3 & 60.6 & 81.5 & 87.9 & 54.9 & 48 & 82.1 & \incell{57.7} & \incell{63.5} & \incell{80.5} & \incell{77.6} & \incell{78.2} & \incell{38.9} & \incell{69.8} & \incell{62.8} & \incell{76.9} & \incell{64.2} & 69.4 \\
CROWD~\cite{majee2025looking} & 84.1 & 84.5 & 73.9 & 60.0 & 65.1 & 80.1 & 89.3 & 82.7 & 53.3 & 77.4 & \incell{63.4} & \incell{78.5} & \incell{80.9} & \incell{83.4} & \incell{83.9} & \incell{46.5} & \incell{72.6} & \incell{60.9} & \incell{77.9} & \incell{71.5} & 73.5 \\
IPOW~\cite{lv2026knowing} & 79.8 & 83.7 & 78.0 & 63.1 & 65.1 & 81.3 & 87.0 & 84.8 & 62.0 & 71.3 & \incell{64.9} & \incell{82.5} & \incell{79.0} & \incell{79.1} & \incell{83.8} & \incell{48.6} & \incell{66.0} & \incell{67.8} & \incell{74.9} & \incell{74.2} & 73.8 \\
COBRA~\cite{pan2026learning} & 88.5 & 85.7 & 79.6 & 63.9 & 71.7 & 85.4 & 88.4 & 87.1 & 59.0 & 86.4 & \incell{55.4} & \incell{82.3} & \incell{88.2} & \incell{86.8} & \incell{69.1} & \incell{36.3} & \incell{86.4} & \incell{74.3} & \incell{81.4} & \incell{85.4} & 77.1 \\
\midrule
GT & 98.7 & 92.9 & 90.5 & 73.8 & 67.6 & 96.1 & 89.4 & 92.5 & 63.5 & 89.0 & \incell{65.6} & \incell{90.7} & \incell{95.6} & \incell{88.7} & \incell{88.7} & \incell{57.3} & \incell{89.0} & \incell{85.2} & \incell{96.7} & \incell{84.3} & 84.8 \\
\textbf{SAE-OVOW} & 97.5 & 91.5 & 92.3 & 75.6 & 76.8 & 95.4 & 95.3 & 92.4 & 81.6 & 87.0 & \incell{83.8} & \incell{89.6} & \incell{94.9} & \incell{96.6} & \incell{95.7} & \incell{54.9} & \incell{87.7} & \incell{85.1} & \incell{94.2} & \incell{89.3} & \textbf{87.9} \\
\midrule
\midrule
\textbf{15 + 5} & aero & cycle & bird & boat & bottle & bus & car & cat & chair & cow & table & dog & horse & bike & person & plant & sheep & sofa & train & tv & mAP \\
\midrule
ORE~\cite{joseph2021towards} & 75.4 & 81.0 & 67.1 & 51.9 & 55.7 & 77.2 & 85.6 & 81.7 & 46.1 & 76.2 & 55.4 & 76.7 & 86.2 & 78.5 & 82.1 & \incell{32.8} & \incell{63.6} & \incell{54.7} & \incell{77.7} & \incell{64.6} & 68.5 \\
PROB~\cite{zohar2023prob} & 77.9 & 77.0 & 77.5 & 56.7 & 63.9 & 75.0 & 85.5 & 82.3 & 50.0 & 78.5 & 63.1 & 75.8 & 80.0 & 78.3 & 77.2 & \incell{38.4} & \incell{69.8} & \incell{57.1} & \incell{73.7} & \incell{64.9} & 70.1 \\
OrthogonalDet~\cite{sun2024orthogonality} & 81.8 & 79.3 & 71.0 & 71.0 & 58.8 & 62.1 & 82.6 & 89.7 & 79.8 & 47.0 & 80.5 & 61.1 & 79.9 & 80.2 & 81.6 & \incell{44.2} & \incell{65.5} & \incell{71.5} & \incell{75.6} & \incell{74.2} & 72.6 \\
CROWD~\cite{majee2025looking} & 82.8 & 80.6 & 72.5 & 59.6 & 61.3 & 83.1 & 89.3 & 83 & 49.2 & 86.1 & 62.2 & 83.7 & 86 & 80.3 & 82.8 & \incell{46.1} & \incell{80} & \incell{63.7} & \incell{79.5} & \incell{75.6} & 74.4 \\
IPOW~\cite{lv2026knowing} & 77.9 & 79.5 & 77.0 & 65.7 & 63.0 & 82.2 & 86.2 & 87.7 & 56.6 & 82.8 & 68.9 & 86.7 & 85.9 & 79.6 & 84.8 & \incell{44.6} & \incell{71.7} & \incell{68.6} & \incell{74.6} & \incell{75.2} & 75.0 \\
COBRA~\cite{pan2026learning} & 89.1 & 85.6 & 79.9 & 66.3 & 72.7 & 85.9 & 88.3 & 85.3 & 60.0 & 87.5 & 61.0 & 83.0 & 89.1 & 86.4 & 70.3 & \incell{33.2} & \incell{82.8} & \incell{70.4} & \incell{72.3} & \incell{85.7} & 76.7 \\
\midrule
GT & 98.7 & 92.9 & 90.5 & 73.8 & 67.6 & 96.1 & 89.4 & 92.5 & 63.5 & 89.0 & 65.6 & 90.7 & 95.6 & 88.7 & 88.7 & \incell{57.3} & \incell{89.0} & \incell{85.2} & \incell{96.7} & \incell{84.3} & 84.8 \\
\textbf{SAE-OVOW} & 96.9 & 91.0 & 92.0 & 75.3 & 76.4 & 95.4 & 95.1 & 92.1 & 81.2 & 86.3 & 83.2 & 88.7 & 94.6 & 95.8 & 95.2 & \incell{54.5} & \incell{87.5} & \incell{84.7} & \incell{93.8} & \incell{88.8} & \textbf{87.4} \\
\midrule
\midrule
\textbf{19 + 1} & aero & cycle & bird & boat & bottle & bus & car & cat & chair & cow & table & dog & horse & bike & person & plant & sheep & sofa & train & tv & mAP \\
\midrule
ORE~\cite{joseph2021towards} & 67.3 & 76.8 & 60 & 48.4 & 58.8 & 81.1 & 86.5 & 75.8 & 41.5 & 79.6 & 54.6 & 72.8 & 85.9 & 81.7 & 82.4 & 44.8 & 75.8 & 68.2 & 75.7 & \incell{60.1} & 68.8 \\
PROB~\cite{zohar2023prob} & 80.3 & 78.9 & 77.6 & 59.7 & 63.7 & 75.2 & 86.0 & 83.9 & 53.7 & 82.8 & 66.5 & 82.7 & 80.6 & 83.8 & 77.9 & 48.9 & 74.5 & 69.9 & 77.6 & \incell{48.5} & 72.6 \\
OrthogonalDet~\cite{sun2024orthogonality} & 81.8 & 82.6 & 77.0 & 56.3 & 66.0 & 74.4 & 88.5 & 78.7 & 51.2 & 84.3 & 63.1 & 84.4 & 81.3 & 78.8 & 80.9 & 46.8 & 77.9 & 68.6 & 74.1 & \incell{74.5} & 73.6 \\
CROWD~\cite{majee2025looking} & 81.7 & 80.3 & 77.4 & 57.2 & 66.8 & 80.7 & 87.1 & 67.9 & 49.4 & 87.3 & 65.6 & 84.2 & 85.4 & 79.9 & 81.6 & 48.6 & 77.0 & 69.0 & 82.2 & \incell{75.3} & 74.2 \\
IPOW~\cite{lv2026knowing} & 81.1 & 78.7 & 78.2 & 56.3 & 63.5 & 77.2 & 86.2 & 86.8 & 59.5 & 79.8 & 64.7 & 86.3 & 83.0 & 78.8 & 83.2 & 49.3 & 74.4 & 71.6 & 81.0 & \incell{71.0} & 74.5 \\
COBRA~\cite{pan2026learning} & 86.0 & 85.3 & 82.1 & 65.3 & 71.9 & 86.6 & 88.1 & 87.6 & 59.0 & 87.9 & 59.3 & 84.7 & 87.8 & 86.9 & 69.6 & 39.1 & 87.3 & 73.7 & 81.1 & \incell{82.1} & 77.6 \\
\midrule
GT & 98.7 & 92.9 & 90.5 & 73.8 & 67.6 & 96.0 & 89.4 & 92.5 & 63.6 & 89.0 & 65.5 & 90.7 & 95.6 & 88.7 & 88.7 & 57.3 & 89.0 & 85.2 & 96.7 & \incell{84.3} & 84.8 \\
\textbf{SAE-OVOW} & 96.5 & 91.0 & 91.1 & 74.9 & 76.0 & 95.2 & 95.0 & 91.6 & 80.5 & 86.2 & 82.2 & 88.5 & 93.8 & 95.1 & 95.0 & 53.7 & 86.8 & 83.8 & 93.6 & \incell{88.6} & \textbf{87.0} \\
\bottomrule
\end{tabular}}
\end{table*}

\noindent\textbf{Unknown discovery and known-class recognition.} SAE-OVOW achieves the highest U-Recall in all six tasks with unknown classes across the two benchmarks (Table~\ref{tab:overall}). Compared with DEUS~\cite{heo2026detecting}, the mean gain in U-Recall over Tasks~1 to~3 is 1.1 points on M-OWODB and 5.2 points on S-OWODB. Averaging overall known-class mAP across all four tasks gives gains of 1.5 and 5.4 points, respectively. With the detector and class embeddings held fixed, SAE-OVOW raises U-Recall from 69.2 to 75.6 over OW-OVD$^{*}$ on S-OWODB Task~2, while overall mAP increases from 59.6 to 60.4. The gains differ between class groups. On M-OWODB Task~2, mAP rises from 65.5 to 67.8 for previous classes but falls from 47.7 to 46.3 for new classes. On S-OWODB, ENC-DETR leads in Task~1 mAP, and COBRA leads on newly introduced classes in the remaining tasks.

\par\smallskip
\noindent\textbf{Confusion between known and unknown objects.} Higher unknown recall can coincide with more unknown objects receiving known labels. Table~\ref{tab:conf} measures both outcomes on M-OWODB. Among the methods reporting these metrics in the table, SAE-OVOW has the highest U-Recall and the lowest WI and A-OSE in all three tasks. In Task~1, it improves U-Recall over CROWD from 57.9 to 66.0 while reducing A-OSE from 3,823 to 1,531. The recall gap narrows in Task~3 (71.0 versus 69.6), but WI remains lower (0.0018 versus 0.0066), as does A-OSE (938 versus 1,266). These comparisons concern confusion with known classes. Precision among unknown predictions also depends on background false positives.

\begin{table*}[t]
\centering
\caption{Ablations on M-OWODB Task~1. (a) OOD only sets the unknown score to $0.5(1-\max(P_C))$. Without mining, all unmatched regions ($S_i\leq\alpha$) form the comparison set. (b) Alternative representations and factor selection rules. (c) Alternative objectness branches on frozen features. K-mAP denotes known-class mAP. Bold marks the best values within each panel, including ties.}
\label{tab:ablation}
\footnotesize
\setlength{\tabcolsep}{3.4pt}
\renewcommand{\arraystretch}{1.04}
\begin{minipage}[t]{0.32\linewidth}
\centering
\textit{(a) Component ablation}\par\smallskip
\scriptsize
\setlength{\tabcolsep}{2.40pt}
\resizebox{\linewidth}{!}{\begin{tabular}{l
                >{\columncolor{urecallshade}}c
                >{\columncolor{urecallshade}}c
                c c}
\toprule
Method
& \cellcolor{urecallhead}\makecell{U-Recall\\($\uparrow$)}
& \cellcolor{urecallhead}\makecell{WI\\($\downarrow$)}
& \cellcolor{metricblue}\makecell{A-OSE\\($\downarrow$)}
& \cellcolor{metricblue}\makecell{K-mAP\\($\uparrow$)} \\
\midrule
OOD only
& 29.2 & 0.0090 & 1553 & 65.7 \\
All directions
& 57.7 & 0.0319 & 5391 & 66.5 \\
JSD rank
& 65.8 & 0.0133 & 1969 & \textbf{66.6} \\
w/o mining
& 63.5 & 0.0179 & 1547 & 65.9 \\
\textbf{SAE-OVOW}
& \textbf{66.0} & \textbf{0.0047}
& \textbf{1531} & \textbf{66.6} \\
\bottomrule
\end{tabular}}
\end{minipage}
\hfill
\begin{minipage}[t]{0.32\linewidth}
\centering
\textit{(b) Representation and selection}\par\smallskip
\scriptsize
\setlength{\tabcolsep}{2.40pt}
\resizebox{\linewidth}{!}{\begin{tabular}{l
                >{\columncolor{urecallshade}}c
                >{\columncolor{urecallshade}}c
                c c}
\toprule
Method
& \cellcolor{urecallhead}\makecell{U-Recall\\($\uparrow$)}
& \cellcolor{urecallhead}\makecell{WI\\($\downarrow$)}
& \cellcolor{metricblue}\makecell{A-OSE\\($\downarrow$)}
& \cellcolor{metricblue}\makecell{K-mAP\\($\uparrow$)} \\
\midrule
PCA
& 46.0 & 0.0216 & 1766 & 61.1 \\
Rand. Orth.
& 44.0 & 0.0220 & 1808 & 61.6 \\
Dense SAE
& 29.2 & 0.2021 & 1853 & 65.5 \\
Rand. SAE
& 29.2 & 0.0190 & 1653 & 66.5 \\
\textbf{SAE-OVOW}
& \textbf{66.0} & \textbf{0.0047}
& \textbf{1531} & \textbf{66.6} \\
\bottomrule
\end{tabular}}
\end{minipage}
\hfill
\begin{minipage}[t]{0.32\linewidth}
\centering
\textit{(c) Objectness branches}\par\smallskip
\scriptsize
\setlength{\tabcolsep}{2.40pt}
\resizebox{\linewidth}{!}{\begin{tabular}{l
                >{\columncolor{urecallshade}}c
                >{\columncolor{urecallshade}}c
                c c}
\toprule
Method
& \cellcolor{urecallhead}\makecell{U-Recall\\($\uparrow$)}
& \cellcolor{urecallhead}\makecell{WI\\($\downarrow$)}
& \cellcolor{metricblue}\makecell{A-OSE\\($\downarrow$)}
& \cellcolor{metricblue}\makecell{K-mAP\\($\uparrow$)} \\
\midrule
Binary Obj.
& 45.6 & 0.0294 & 1616 & 66.0 \\
Centerness
& 46.4 & 0.0307 & 1561 & 64.5 \\
IoU Obj.
& 36.0 & 0.0298 & 1656 & 66.3 \\
Gaussian Obj.
& 22.9 & 0.0309 & 1557 & 65.9 \\
\textbf{SAE-OVOW}
& \textbf{66.0} & \textbf{0.0047}
& \textbf{1531} & \textbf{66.6} \\
\bottomrule
\end{tabular}}
\end{minipage}
\end{table*}

\par\smallskip
\noindent\textbf{Driving scenes.} The balance between recall and confusion changes as the vocabulary expands on nu-OWODB (Table~\ref{tab:nu}). In Task~1, SAE-OVOW trails OVOW in both U-Recall (41.1 versus 45.5) and known-class mAP (22.1 versus 28.1), although it records the lowest WI (0.0008) and A-OSE (215). With pedestrians added in Task~2, SAE-OVOW reaches 43.8 U-Recall, 3.0 points above OVOW, while WI and A-OSE fall to 0.0004 and 151. In Task~3, SAE-OVOW performs better on newly introduced classes (26.9 versus 24.5 mAP) and slightly worse on previous classes (23.6 versus 23.8). The advantage on new classes thus varies with the stage of vocabulary expansion.

\begin{table*}[t]
\caption{Effect of sparse factor objectness across frozen detectors on M-OWODB. Each detector is evaluated with uncertainty alone and with SAE-OVOW. YWorld-M and YWorld-L denote YOLO-World-M and YOLO-World-L. Grounding DINO and GLIP use the Tiny variants. K-mAP denotes known-class mAP.}
\label{tab:model_l_m}
\centering

\setlength{\tabcolsep}{3.65pt}
\renewcommand{\arraystretch}{1.04}

\resizebox{\linewidth}{!}{\begin{tabular}{
l|
>{\columncolor{urecallshade}}c
>{\columncolor{urecallshade}}c
c c|
>{\columncolor{urecallshade}}c
>{\columncolor{urecallshade}}c
c c|
>{\columncolor{urecallshade}}c
>{\columncolor{urecallshade}}c
c c
}
\toprule
Task IDs ($\rightarrow$)
& \multicolumn{4}{c|}{Task 1}
& \multicolumn{4}{c|}{Task 2}
& \multicolumn{4}{c}{Task 3} \\
\midrule

Models
& \cellcolor{urecallhead}U-Recall ($\uparrow$)
& \cellcolor{urecallhead}WI ($\downarrow$)
& \cellcolor{urecallhead}A-OSE ($\downarrow$)
& \cellcolor{metricblue}K-mAP ($\uparrow$)

& \cellcolor{urecallhead}U-Recall ($\uparrow$)
& \cellcolor{urecallhead}WI ($\downarrow$)
& \cellcolor{urecallhead}A-OSE ($\downarrow$)
& \cellcolor{metricblue}K-mAP ($\uparrow$)

& \cellcolor{urecallhead}U-Recall ($\uparrow$)
& \cellcolor{urecallhead}WI ($\downarrow$)
& \cellcolor{urecallhead}A-OSE ($\downarrow$)
& \cellcolor{metricblue}K-mAP ($\uparrow$)\\
\midrule

YWorld-M + OOD only
& 20.7 & 0.0024 & 433 & 53.4
& 22.3 & 0.0023 & 185 & 52.8
& 27.1 & 0.0020 & 152 & 44.4 \\

YWorld-L + OOD only
& 28.5 & 0.0025 & 462 & 55.1
& 29.3 & 0.0023 & 186 & 55.0
& 36.6 & 0.0024 & 151 & 46.0 \\

YWorld-M + SAE-OVOW
& 48.6 & 0.0016 & 391 & 52.3
& 55.9 & 0.0018 & 166 & 52.0
& 60.1 & 0.0012 & 135 & 43.7 \\

YWorld-L + SAE-OVOW
& 49.8 & 0.0020 & 421 & 54.2
& 58.0 & 0.0020 & 167 & 54.1
& 65.4 & 0.0016 & 142 & 45.6 \\

\midrule
Grounding DINO + OOD only
& 39.3 & 0.0044 & 2871 &  64.4
& 39.7 & 0.0030 & 504 & 62.8
& 42.5 & 0.0017 & 78 & 50.1 \\

GLIP + OOD only
& 33.0 & 0.0034 & 3507 & 62.8
& 35.9 & 0.0024 & 2065 & 53.5
& 43.1 & 0.0014 & 1453 & 46.4\\

Grounding DINO + SAE-OVOW
& 63.3 & 0.0043 & 307 & 64.1
& 61.2 & 0.0023 & 85 & 62.0
& 61.2 & 0.0018 & 77 & 49.0 \\

GLIP + SAE-OVOW
& 53.1 & 0.0019 & 1424 & 61.9
& 62.9 & 0.0021 & 2087 & 53.4
& 57.5 & 0.0012 & 1270 & 47.4 \\

\bottomrule
\end{tabular}}

\end{table*}

\par\smallskip
\noindent\textbf{Single-step incremental detection.} Table~\ref{tab:voc} evaluates recognition after adding the remaining VOC classes in a single step. SAE-OVOW achieves 87.9, 87.4, and 87.0 mAP under the $10{+}10$, $15{+}5$, and $19{+}1$ splits, respectively. The supervised GT reference reports 84.8 mAP in each split. In the $10{+}10$ split, SAE-OVOW improves AP for both a previous class (\emph{chair}, 63.5 to 81.6) and a newly introduced class (\emph{table}, 65.6 to 83.8), while AP for \emph{plant} falls from 57.3 to 54.9. These results compare recognition systems after expansion. Since all 20 classes are known at evaluation, this experiment cannot isolate the contribution of sparse factors to unknown discovery.

\subsection{Ablation Studies}

\noindent\textbf{Mining and factor selection.} On M-OWODB Task~1, pooling all factors raises U-Recall from 29.2 to 57.7 over uncertainty alone, but A-OSE rises from 1,553 to 5,391 (Table~\ref{tab:ablation}(a)). Ranking eligible factors by JSD increases recall to 65.8 and reduces A-OSE to 1,969. Adding the decoder diversity penalty changes recall by only 0.2 points, yet lowers WI from 0.0133 to 0.0047 and A-OSE to 1,531 at the same 66.6 K-mAP. The comparison set also matters. Mining candidates instead of using all unmatched regions raises recall from 63.5 to 66.0 and K-mAP from 65.9 to 66.6. The OOD-only baseline fixes objectness at 0.5, so the full comparison changes both proposal ranking and the scale of unknown scores relative to known scores.

\par\smallskip
\noindent\textbf{Representation and selection.} Table~\ref{tab:ablation}(b) separates the choice of representation from the choice of factors. Principal component analysis (PCA) and random orthogonal directions yield 46.0 and 44.0 U-Recall, respectively. A dense autoencoder trained without the sparsity penalty gives 29.2. Randomly choosing factors from the sparse dictionary also gives 29.2, despite a K-mAP of 66.5. With the same sparse dictionary, the proposed selection rule reaches 66.0 U-Recall and 66.6 K-mAP. WI drops from 0.0190 to 0.0047 and A-OSE from 1,653 to 1,531 relative to random selection. Thus learning a sparse dictionary alone does not account for the improvement in discovery.

\par\smallskip
\noindent\textbf{Objectness branches.} Table~\ref{tab:ablation}(c) compares four alternatives on frozen detector features. A binary classifier~\cite{ren2015faster,kim2022learning}, an IoU predictor~\cite{jiang2018acquisition,kim2022learning}, and a Gaussian likelihood model based on PROB~\cite{zohar2023prob} achieve similar K-mAP (66.0, 66.3, and 65.9), yet their U-Recall ranges from 22.9 to 45.6. FCOS centerness~\cite{tian2019fcos} gives the highest recall among these alternatives (46.4) and the lowest K-mAP (64.5). SAE-OVOW improves on centerness by 19.6 points in U-Recall and 2.1 points in K-mAP. A-OSE falls from 1,561 to 1,531, so the main gain is in the fraction of unknown objects recovered.

\begin{table*}[t]
\centering
\caption{Sensitivity to matching, selection, and pooling on M-OWODB and S-OWODB.
Panels (a) and (b) vary the matching threshold in the initial and incremental settings.
Panels (c), (d), and (e) vary the JSD weight, activation thresholds, and pooling rule.
In (d), threshold values are powers of ten with the displayed exponents.
$-\infty$ indicates a zero threshold. Panel (f) reports Task~1 results for three SAE training seeds.
Gray cells mark the defaults.}
\label{tab:hyper}
\footnotesize
\setlength{\tabcolsep}{6.78pt}
\renewcommand{\arraystretch}{.945}
\begin{minipage}{\linewidth}
\centering
\begin{minipage}[t]{.489\linewidth}
\centering
\textit{(a) Initial-task matching $\alpha$}\par\smallskip
\resizebox{\linewidth}{!}{%
\begin{tabular}{@{}l|ccc|ccc}
\toprule
\multicolumn{1}{@{}l|}{Setting}
& \multicolumn{3}{c|}{\textbf{M-OWODB}}
& \multicolumn{3}{c}{\textbf{S-OWODB}} \\
\cmidrule(lr){2-4} \cmidrule(l){5-7}
$\alpha$
& U-mAP & U-Recall & K-mAP
& U-mAP & U-Recall & K-mAP \\
\midrule
0.5  & 5.2 & 65.8 & 66.6 & 12.5 & 70.5 & 72.9 \\
0.55 & \cellcolor{gray!15}5.3 & \cellcolor{gray!15}66.0 & \cellcolor{gray!15}66.6 & 12.6 & 70.7 & 72.9 \\
0.6  & 5.3 & 66.0 & 66.6 & 12.6 & 70.7 & 72.9 \\
0.65 & 5.3 & 65.9 & 66.6 & 12.7 & 70.6 & 72.9 \\
0.7  & 5.3 & 66.0 & 66.6 & 12.6 & 70.7 & 72.9 \\
0.75 & 5.3 & 66.0 & 66.6 & \cellcolor{gray!15}12.8 & \cellcolor{gray!15}70.8 & \cellcolor{gray!15}72.9 \\
0.8  & 5.3 & 66.0 & 66.6 & 12.6 & 70.8 & 72.9 \\
0.85 & 5.2 & 66.0 & 66.6 & 12.7 & 70.8 & 72.9 \\
0.9  & 5.2 & 65.9 & 66.6 & 12.8 & 70.6 & 72.9 \\
0.95 & 5.1 & 65.4 & 66.6 & 12.8 & 70.7 & 72.9 \\
\bottomrule
\end{tabular}%
}
\end{minipage}%
\hfill%
\begin{minipage}[t]{.489\linewidth}
\centering
\textit{(b) Incremental matching $\alpha$}\par\smallskip
\resizebox{\linewidth}{!}{%
\begin{tabular}{@{}l|ccc|ccc}
\toprule
\multicolumn{1}{@{}l|}{Setting}
& \multicolumn{3}{c|}{\textbf{M-OWODB}}
& \multicolumn{3}{c}{\textbf{S-OWODB}} \\
\cmidrule(lr){2-4} \cmidrule(l){5-7}
$\alpha$
& U-mAP & U-Recall & K-mAP
& U-mAP & U-Recall & K-mAP \\
\midrule
0.5  & 3.5 & 64.8 & 57.0 & 8.1 & 74.8 & 60.4 \\
0.55  & \cellcolor{gray!15}3.7 & \cellcolor{gray!15}66.7 & \cellcolor{gray!15}57.0 & 8.5 & 74.8 & 60.4 \\
0.6  & 3.7 & 66.7 & 57.0 & 8.5 & 74.8 & 60.4 \\
0.65  & 3.8 & 66.6 & 57.0 & 8.4 & 74.8 & 60.4 \\
0.7  & 3.8 & 66.7 & 57.1 & 8.3 & 75.6 & 60.4 \\
0.75  & 3.8 & 66.7 & 57.1 & \cellcolor{gray!15}8.3 & \cellcolor{gray!15}75.6 & \cellcolor{gray!15}60.4 \\
0.8  & 3.8 & 66.7 & 57.0 & 7.8 & 75.7 & 60.4 \\
0.85  & 3.8 & 66.7 & 57.0 & 7.8 & 75.7 & 60.4 \\
0.9  & 3.8 & 66.7 & 57.0 & 7.8 & 75.7 & 60.4 \\
0.95  & 3.9 & 66.7 & 57.0 & 7.8 & 76.5 & 60.4 \\
\bottomrule
\end{tabular}%
}
\end{minipage}
\par\vspace{7pt}

\begin{minipage}[t]{.489\linewidth}
\centering
\vphantom{$\tau_f$}\strut\textit{(c) Similarity weight $\beta$}\par\smallskip
\resizebox{\linewidth}{!}{%
\begin{tabular}{@{}l|ccc|ccc}
\toprule
\multicolumn{1}{@{}l|}{Setting}
& \multicolumn{3}{c|}{\textbf{M-OWODB}}
& \multicolumn{3}{c}{\textbf{S-OWODB}} \\
\cmidrule(lr){2-4} \cmidrule(l){5-7}
$\beta$\vphantom{$\tau_f$}
& U-mAP & U-Recall & K-mAP
& U-mAP & U-Recall & K-mAP \\
\midrule
0.1  & 4.8 & 64.8 & 66.6 & 9.6 & 68.1 & 72.6 \\
0.2  & 5.5 & 66.7 & 66.6
     & 11.0 & 68.0 & 72.6 \\
0.3  & 5.4 & 66.1 & 66.6 & 11.9 & 70.0 & 72.9 \\
0.4  & 5.5 & 65.8 & 66.6 & 12.8 & 70.8 & 72.8 \\
0.5  & 5.4 & 66.1 & 66.6 & 12.9 & 70.9 & 72.9 \\
0.6  & \cellcolor{gray!15}5.3 & \cellcolor{gray!15}66.0 & \cellcolor{gray!15}66.6 & \cellcolor{gray!15}12.8 & \cellcolor{gray!15}70.8 & \cellcolor{gray!15}72.9 \\
0.7  & 5.2 & 66.0 & 66.6 & 12.5 & 70.8 & 72.8 \\
0.8  & 5.3 & 65.9 & 66.6
     & 12.0 & 71.1 & 72.9 \\
0.9  & 5.3 & 65.9 & 66.6 & 12.0 & 71.0 & 72.8 \\
1.0  & 5.3 & 65.8 & 66.6 & 12.0 & 71.0 & 72.8 \\
\bottomrule
\end{tabular}%
}
\end{minipage}%
\hfill%
\begin{minipage}[t]{.489\linewidth}
\centering
\setlength{\tabcolsep}{5.3726pt}
\strut\textit{(d) Reliability thresholds $\tau_f$ and $\tau_\mu$}\par\smallskip
\resizebox{\linewidth}{!}{%
\begin{tabular}{@{}cc|ccc|ccc}
\toprule
\multicolumn{2}{@{}c|}{Setting}
& \multicolumn{3}{c|}{\textbf{M-OWODB}}
& \multicolumn{3}{c}{\textbf{S-OWODB}} \\
\cmidrule(lr){3-5}
\cmidrule(l){6-8}
$\tau_f$ & $\tau_{\mu}$
& U-mAP & U-Recall & K-mAP
& U-mAP & U-Recall & K-mAP \\
\midrule
-1 & -1 & 0.0 & 17.4 & 56.5 & 0.0 & 15.3 & 61.6 \\
-4 & -1 & 0.0 & 18.1 & 59.1 & 0.1 & 16.3 & 63.8 \\
-7 & -1 & 0.0 & 19.1 & 59.1 & 0.1 & 16.3 & 63.8 \\
-1 & -2 & 0.1 & 29.2 & 59.6 & 0.1 & 20.4 & 64.6 \\
-4 & -2 & 5.2 & 60.8 & 66.4 & 8.2 & 66.6 & 72.7 \\
-7 & -2 & 5.3 & 60.9 & 66.4 & 8.3 & 66.6 & 72.7 \\
-1 & -3 & 0.1 & 28.2 & 59.6 & 0.0 & 2.4 & 64.6 \\
-4 & -3 & 5.3 & 66.0 & 66.6
        & 12.8 & 70.8 & 72.9 \\
-7 & -3 & \cellcolor{gray!15}5.3 & \cellcolor{gray!15}66.0 & \cellcolor{gray!15}66.6
        & \cellcolor{gray!15}12.8 & \cellcolor{gray!15}70.8 & \cellcolor{gray!15}72.9 \\
$-\infty$ & $-\infty$ & 5.2 & 65.8 & 66.6 & 12.6 & 70.8 & 72.8 \\
\bottomrule
\end{tabular}%
}
\end{minipage}
\par\vspace{7pt}

\begin{minipage}[t]{.489\linewidth}
\centering
\setlength{\tabcolsep}{4.7535pt}
\textit{(e) Aggregation rule}\par\smallskip
\resizebox{\linewidth}{!}{%
\begin{tabular}{@{}l|ccc|ccc}
\toprule
\multicolumn{1}{@{}l|}{Setting}
& \multicolumn{3}{c|}{\textbf{M-OWODB}}
& \multicolumn{3}{c}{\textbf{S-OWODB}} \\
\cmidrule(lr){2-4} \cmidrule(l){5-7}
Aggr.
& U-mAP & U-Recall & K-mAP
& U-mAP & U-Recall & K-mAP \\
\midrule
Bin Gate & 0.4 & 50.0 & 57.7 & 0.4 & 43.0 & 62.4 \\
Max  & 3.2 & 67.0 & 67.6 & 9.7 & 67.8 & 72.4 \\
Mean & 3.8 & 67.6 & 67.4 & 10.3 & 69.7 & 72.3 \\
Softmax (ours) & \cellcolor{gray!15}5.3 & \cellcolor{gray!15}66.0 & \cellcolor{gray!15}66.6 & \cellcolor{gray!15}12.8 & \cellcolor{gray!15}70.8 & \cellcolor{gray!15}72.9 \\
\bottomrule
\end{tabular}%
}
\end{minipage}%
\hfill%
\begin{minipage}[t]{.489\linewidth}
\centering
\setlength{\tabcolsep}{3.7191pt}
\textit{(f) Robustness to SAE training seeds}\par\smallskip
\resizebox{\linewidth}{!}{%
\begin{tabular}{l|ccc|ccc}
\toprule
\multirow{2}{*}{Seed}
  & \multicolumn{3}{c|}{\textbf{M-OWODB Task~1}}
  & \multicolumn{3}{c}{\textbf{S-OWODB Task~1}} \\
\cmidrule(lr){2-4}\cmidrule(l){5-7}
  & U-mAP
  & U-Recall
  & K-mAP
  & U-mAP
  & U-Recall
  & K-mAP \\
\midrule
\cellcolor{gray!15}42
  & \cellcolor{gray!15}5.3
  & \cellcolor{gray!15}66.0
  & \cellcolor{gray!15}66.6
  & \cellcolor{gray!15}12.8
  & \cellcolor{gray!15}70.8
  & \cellcolor{gray!15}72.9 \\
5407
  & 5.4 & 66.9 & 66.7
  & 13.1 & 70.3 & 71.6 \\
6407
  & 5.7 & 65.0 & 66.6
  & 12.6 & 70.5 & 71.6 \\
\textbf{Mean$\pm$std}
  & \textbf{5.5$\pm$0.2}
  & \textbf{66.0$\pm$1.0}
  & \textbf{66.6$\pm$0.1}
  & \textbf{12.8$\pm$0.3}
  & \textbf{70.5$\pm$0.3}
  & \textbf{72.0$\pm$0.8} \\
\bottomrule
\end{tabular}%
}
\end{minipage}
\end{minipage}
\end{table*}

\subsection{Functional Analysis of Sparse Factors}

\begin{figure}[!t]
\centering
\includegraphics[width=\columnwidth]{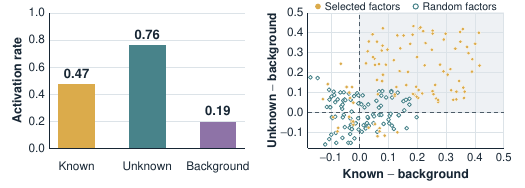}\par
\noindent\makebox[.5\columnwidth]{\footnotesize (a) Activation rates}%
\makebox[.5\columnwidth]{\footnotesize (b) Foreground selectivity}\par
\vspace{3pt}
\includegraphics[width=\columnwidth]{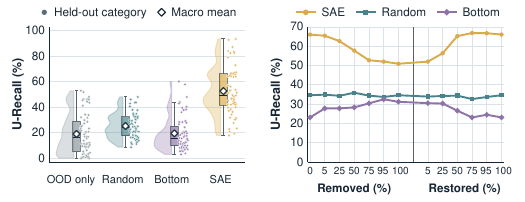}\par
\noindent\makebox[.5\columnwidth]{\footnotesize (c) Per-category recall}%
\makebox[.5\columnwidth]{\footnotesize (d) Factor exclusion and recovery}\par
\caption{\textbf{Factor responses and unknown recall on M-OWODB Task~1.} (a) Activation rates for known objects, unknown objects, and background. (b) Each point represents one factor. The shaded quadrant indicates higher activation rates on both object groups than on background. (c) Dots represent held-out categories and diamonds show mean recall across categories. (d) We replace excluded factors during selection to keep the budget at 100, then restore them in rank order.}
\label{fig:factor}
\end{figure}

\noindent\textbf{Responses to objects and background.} On M-OWODB Task~1, the selected set has an activation rate of 0.76 on unknown regions, four times the rate of 0.19 on background (Fig.~\ref{fig:factor}(a)). The rate on known regions is 0.47. This pattern also appears at the level of individual factors. Most selected factors respond more often to both known and unknown objects than to background, whereas randomly sampled factors cluster near zero on both activation gaps (Fig.~\ref{fig:factor}(b)). When we hold out one category at a time, the selected set achieves higher mean U-Recall across categories than uncertainty alone, random selection, or selection from the bottom of the ranking (Fig.~\ref{fig:factor}(c)).

\par\smallskip
\noindent\textbf{Replacing and restoring factors.} To test whether the identities of the factors matter at a fixed budget, we start with 100 factors from the top of the ranking, a random sample, or the bottom of the ranking. At each exclusion ratio, we remove a fraction of the original factors from the candidate pool and select replacements to keep the set size at 100. We then restore the excluded factors in rank order. In Fig.~\ref{fig:factor}(d), replacing the entire top set reduces U-Recall from about 66\% to 51\%. Restoring half of the set recovers recall to about 65\%. The random and bottom sets start at lower recall and show smaller changes. This intervention measures the collective contribution of the selected factors while controlling their number.

\subsection{Generalization Across Detectors}

Table~\ref{tab:model_l_m} compares sparse factor objectness with uncertainty alone using the same frozen detector within each pair. U-Recall increases in all 12 comparisons across three tasks. Gains range from 27.9 to 33.6 points for YOLO-World-M and from 21.3 to 28.8 for YOLO-World-L~\cite{cheng2024yolo}. They range from 18.7 to 24.0 points for Grounding DINO~\cite{liu2024groundingdino} and from 14.4 to 27.0 for GLIP~\cite{li2022grounded}. K-mAP decreases in 11 comparisons by at most 1.1 points and increases by 1.0 point on GLIP Task~3. WI and A-OSE each decrease in 11 comparisons, with different exceptions. WI increases from 0.0017 to 0.0018 for Grounding DINO on Task~3, and A-OSE rises from 2,065 to 2,087 for GLIP on Task~2. The consistent gain across detectors is in unknown recall.

\begin{figure*}[!t]
\centering
\begin{minipage}{.92\linewidth}
\centering
\includegraphics[width=\linewidth]{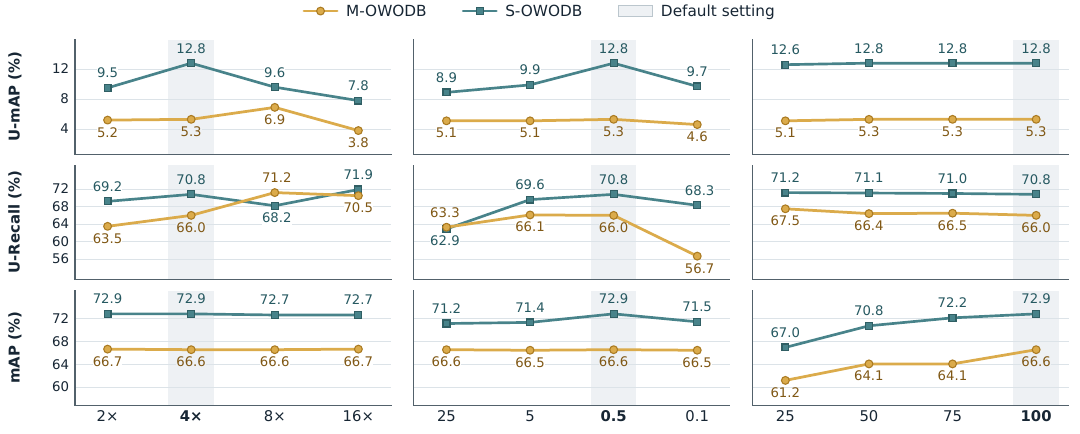}
\par\vspace{3pt}

{\footnotesize
\makebox[\linewidth][l]{%
  \hspace*{0.21589\linewidth}%
  \makebox[0pt][c]{(a) Dictionary expansion}%
  \hspace*{0.31403\linewidth}%
  \makebox[0pt][c]{(b) Active fraction $s$ (\%)}%
  \hspace*{0.31403\linewidth}%
  \makebox[0pt][c]{(c) Selected directions $k$}%
}\par}
\end{minipage}

\caption{\textbf{Sensitivity to the sparse representation on M-OWODB and S-OWODB.} Columns vary the expansion ratio, active fraction, and factor budget individually. Rows show U-mAP, U-Recall, and known-class mAP. Gray bands mark the default settings.}
\label{fig:sensitivity}
\end{figure*}

\begin{figure*}[t]
\centering
\includegraphics[width=.9\linewidth]{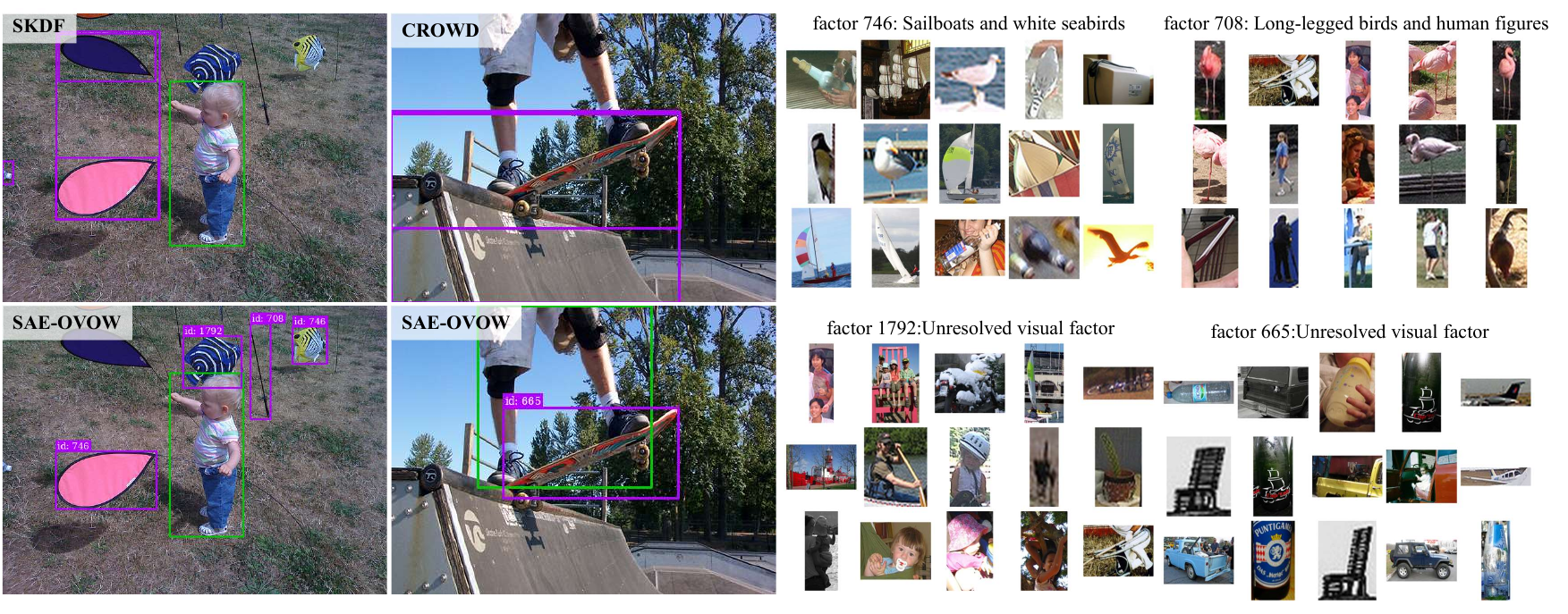}\\[-2pt]
\makebox[.45\linewidth]{\footnotesize (a) Detection results}\makebox[.45\linewidth]{\footnotesize (b) Regions with high factor responses}
\caption{\textbf{Unknown detections on M-OWODB Task~1.} (a) SKDF and CROWD predictions appear above those of SAE-OVOW. The number beside each SAE-OVOW detection identifies its strongest selected factor. All active selected factors contribute to the score. (b) Crops with high responses show recurring patterns for factors 746 and 708. Factors 1792 and 665 have no clear visual interpretation.}
\label{fig:qual}
\end{figure*}

\begin{figure}[!t]
\centering
\includegraphics[width=.98\linewidth]{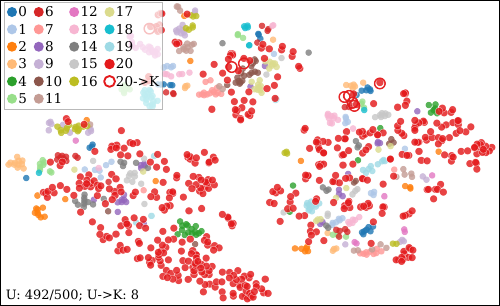}
\par\vspace{4pt}
\caption{\textbf{Projection of matched regions on M-OWODB Task~1.} Labels 0 to 19 denote known classes. Of 500 unknown regions matched to ground truth in this visualization, 492 receive the unknown label (filled red circles) and eight receive known labels (open red circles). The projection excludes missed objects.}
\label{fig:proj}
\end{figure}

\subsection{Hyperparameter and Robustness Analysis}

We vary the matching threshold, factor selection rule, pooling operation, and SAE training seed while holding the images and annotations fixed. We report U-mAP alongside U-Recall because a detector can recover many unknown instances yet rank false positives above correct detections.

\par\smallskip
\noindent\textbf{Proposal matching.} Raising $\alpha$ makes it harder for a proposal to enter the known-aligned set in Eq.~(\ref{eq:positive_embeddings}). More proposals then satisfy the score condition in Eq.~(\ref{eq:mined_embeddings}), although they must still pass the spatial filter. Across the thresholds in Table~\ref{tab:hyper}(a), initial U-Recall varies by at most 0.6 points on either benchmark. In the incremental setting on S-OWODB, raising $\alpha$ from 0.75 to 0.95 increases recall from 75.6 to 76.5 but reduces U-mAP from 8.3 to 7.8 (Table~\ref{tab:hyper}(b)). We keep the initial threshold for each benchmark as the vocabulary expands.

\par\smallskip

\noindent\textbf{Factor selection.} The weight $\beta$ in Eq.~(\ref{eq:transferable_latent_selection}) trades off response similarity against decoder diversity. On S-OWODB, increasing $\beta$ from 0.1 to 0.6 raises U-mAP from 9.6 to 12.8 (Table~\ref{tab:hyper}(c)). With no diversity penalty ($\beta=1$), recall changes little but U-mAP falls to 12.0. The reliability thresholds in Eq.~(\ref{eq:activation_reliability}) have a different effect. The defaults and zero thresholds give nearly identical recall (Table~\ref{tab:hyper}(d)). At $\tau_f=10^{-7}$, increasing $\tau_\mu$ from $10^{-3}$ to $10^{-2}$ reduces recall from 66.0 to 60.9 on M-OWODB and from 70.8 to 66.6 on S-OWODB. The comparison supports a permissive filter, with little evidence of a large gain from the default thresholds alone.

\par\smallskip
\begin{figure*}[t]
\centering
\includegraphics[pagebox=cropbox,width=\linewidth]{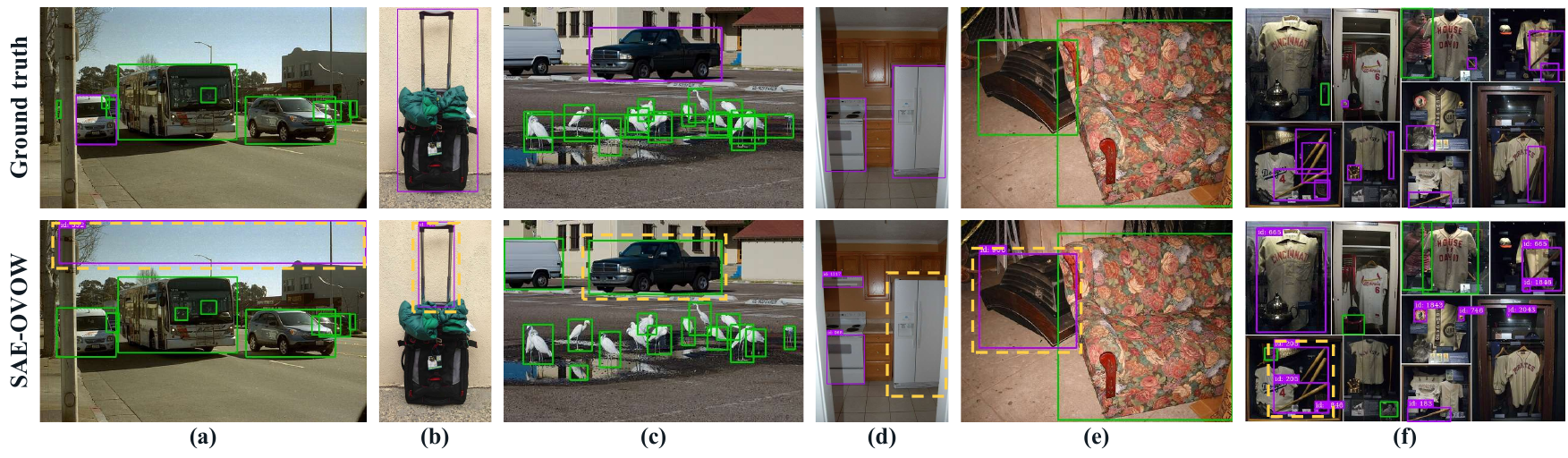}
\caption{\textbf{Failure cases of SAE-OVOW on M-OWODB.} The top row shows ground truth and the bottom row shows predictions. Green and purple boxes denote known and unknown objects, respectively. Yellow dashed boxes highlight (a) a background false positive, (b) detection of an object part, (c) an unknown object classified as known, (d) a missed unknown object, (e) a known object classified as unknown, and (f) a single detection spanning multiple instances.}
\label{fig:failure}
\end{figure*}

\begin{figure*}[t]
\centering
\includegraphics[width=.90\linewidth]{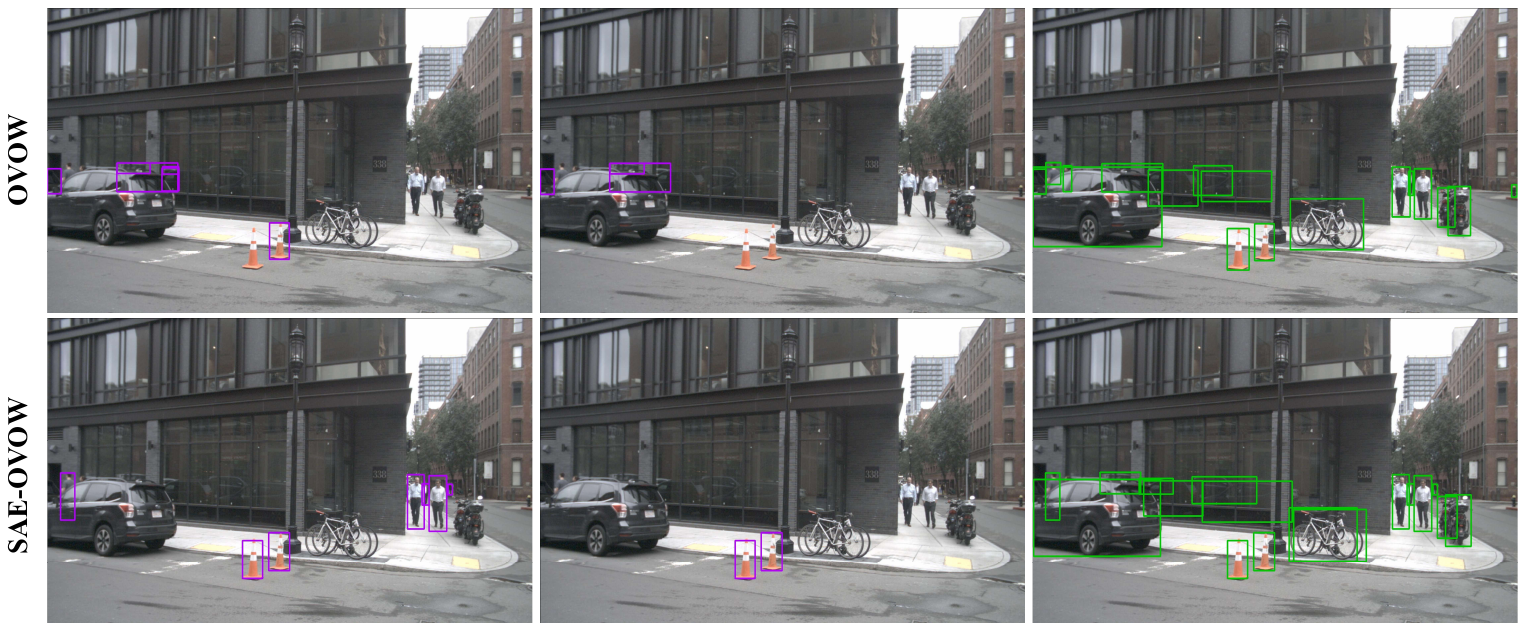}
\caption{\textbf{Vocabulary expansion on nu-OWODB.} OVOW (top) and SAE-OVOW (bottom) process the same scene. The first two columns show unknown predictions. The final column includes known and unknown predictions, although all benchmark classes have entered the vocabulary by Task~3.}
\label{fig:drive}
\end{figure*}

\noindent\textbf{Pooling active factors.} The binary gate in Table~\ref{tab:hyper}(e) assigns objectness 0.5 whenever any selected factor is active and zero otherwise. Among proposals that pass the gate, only known-class uncertainty determines the ranking. This rule yields 0.4 U-mAP on both benchmarks. Softmax weighting gives the highest U-mAP among the tested pooling rules, reaching 5.3 on M-OWODB and 12.8 on S-OWODB. On M-OWODB, mean pooling achieves higher recall (67.6 versus 66.0) and max pooling gives higher known-class mAP (67.6 versus 66.6). The gap between 66.0 U-Recall and 5.3 U-mAP illustrates a remaining limitation. Recovering an unknown instance does not ensure that its detection ranks above false positives.

\par\smallskip
\noindent\textbf{Sensitivity to initialization.} For each of three seeds, we retrain the SAE and repeat factor selection using the same frozen embeddings, data split, hyperparameters, and inference settings. Table~\ref{tab:hyper}(f) reports standard deviations of 1.0 and 0.3 points for U-Recall on M-OWODB and S-OWODB, respectively. The corresponding values for U-mAP are 0.2 and 0.3. On S-OWODB, known-class mAP varies more across seeds, from 71.6 to 72.9. These runs measure variability from SAE training on the fixed split.

\par\smallskip

\noindent\textbf{Dictionary capacity.} A larger dictionary can represent finer visual patterns~\cite{gao2025scaling,chanin2025feature}, but related patterns may split across factors~\cite{chanin2026absorption,bussmann2025learning}. Doubling the expansion ratio from $4\times$ to $8\times$ increases U-mAP from 5.3 to 6.9 on M-OWODB and decreases it from 12.8 to 9.6 on S-OWODB (Fig.~\ref{fig:sensitivity}(a)). We use $4\times$ across benchmarks because the larger dictionary benefits only one of them on this metric.

\par\smallskip
\begin{table*}[t]
\centering
\caption{Visual audit of the 100 factors selected on Task~1 of each benchmark. We label a factor coherent if a recognizable pattern recurs among its 15 most responsive crops. Top 10 counts coherent factors among the ten highest ranked on each benchmark.}
\label{tab:audit}
\footnotesize
\setlength{\tabcolsep}{5pt}
\renewcommand{\arraystretch}{1.04}
\begin{tabularx}{\linewidth}{@{}lcccc>{\raggedright\arraybackslash}X@{}}
\toprule
Benchmark & \makecell{Coherent /\\Audited} & Unresolved & Coherence & Top 10 & Representative visual patterns \\
\midrule
M-OWODB & 54/100 & 46 & 54.0\% & 7/10 & Vehicle rear panels, circular openings, and surface textures\\
S-OWODB & 65/100 & 35 & 65.0\% & 7/10 & Sports fields and crowds, standing people, and collars\\
\midrule
Overall & 119/200 & 81 & 59.5\% & 14/20 & Object parts and shapes, local textures, and scene context\\
\bottomrule
\end{tabularx}
\end{table*}

\noindent\textbf{Activation sparsity.} The active fraction $s$ in Eq.~(\ref{eq:sae_sparsity}) measures how many factors represent a region on average~\cite{cunningham2024sparse,gao2025scaling}. On M-OWODB, reducing $s$ from $0.5\%$ to $0.1\%$ lowers U-Recall from 66.0 to 56.7 (Fig.~\ref{fig:sensitivity}(b)). At $s=25\%$, both benchmarks also show lower recall than at $0.5\%$. Only the intersection of active and selected factors enters Eq.~(\ref{eq:sparse_factor_objectness}). With very sparse codes, this intersection can be empty even for an object. With dense codes, more background regions may activate selected factors.

\par\smallskip
\noindent\textbf{Factor budget.}
The budget $k$ determines how many factors are available
for objectness estimation within each task.
Since only active factors contribute to the weighted
average in Eq.~(\ref{eq:sparse_factor_objectness}), a larger budget does not necessarily
increase objectness scores.
As shown in Fig.~\ref{fig:sensitivity}(c), increasing $k$
from 25 to 50 improves U-mAP by 0.2 percentage points
on both benchmarks.
Further increasing $k$ to 100 leaves U-mAP unchanged
and reduces U-Recall by at most 0.4 percentage points.
We adopt $k=100$ for its higher known-class mAP at
comparable unknown detection performance.

\subsection{Qualitative Analysis}

\noindent\textbf{Detection and factor responses.} In Fig.~\ref{fig:qual}(a), SAE-OVOW separates disc-shaped objects that SKDF misses or merges. It also localizes the skateboard without the oversized box on the ramp predicted by CROWD. Each label identifies the strongest selected factor. The crops in Fig.~\ref{fig:qual}(b) show recurring patterns for factors 746 and 708, while factors 1792 and 665 remain difficult to interpret.\par

\par\smallskip
\noindent\textbf{Predictions on matched regions.} In Fig.~\ref{fig:proj}, unknown regions overlap several groups of known objects. SAE-OVOW assigns the unknown label to 492 of the 500 displayed unknown regions (98.4\%) and known labels to the other eight. This percentage is conditional on matching a ground-truth object and inclusion in the visualization. The 66.0 U-Recall in Table~\ref{tab:overall} uses all annotated unknown instances as its denominator, including objects the detector misses.

\par\smallskip
\noindent\textbf{Failure cases.} Fig.~\ref{fig:failure} separates errors in objectness, localization, and class assignment. SAE-OVOW marks a strip of sky as unknown in (a) and misses a refrigerator in (d). In (b), the box covers only a luggage handle, whereas in (f) it spans two adjacent baseball bats. These examples illustrate why a response to a distinctive part may fail to capture the full extent of an object. The pickup truck in (c) receives a known label, while the known object beside the sofa in (e) receives the unknown label.

\par\smallskip

\noindent\textbf{Vocabulary expansion.} Fig.~\ref{fig:drive} follows one driving scene across three tasks. In Task~1, OVOW labels parts of a vehicle as unknown and misses several pedestrians and traffic cones. SAE-OVOW detects both pedestrians and cones as unknown. Pedestrians enter the vocabulary in Task~2 and cones in Task~3. At each update we retrain the SAE and select factors for the expanded vocabulary. In the final task, the model can still emit unknown predictions, but no benchmark class remains unknown for recall evaluation.

\subsection{Interpretability Analysis}
We inspect the 15 most responsive crops for each of the 100 factors selected on Task~1 of each benchmark~\cite{cunningham2024sparse,lim2025sparse,pach2025sparse}. We describe a factor when a recognizable pattern recurs across its crops and mark it unresolved otherwise. These descriptions play no role in selection or scoring. Table~\ref{tab:audit} reports coherent patterns for 54 factors on M-OWODB and 65 on S-OWODB, or 119 of 200 in total (59.5\%). Seven of the ten highest-ranked factors on each benchmark have a recognizable pattern.

Factor~708, for example, responds to long-legged birds and upright human figures (Fig.~\ref{fig:qual}(b)). Factor~665 gives the strongest response for the skateboard in Fig.~\ref{fig:qual}(a), yet its other crops show no clear common pattern. The visual audit describes what individual factors respond to. The replacement experiment in Fig.~\ref{fig:factor}(d) tests the usefulness of the set as a whole. Neither analysis attributes a detection to a single factor.

\section{Conclusion}
SAE-OVOW uses sparse visual factors to distinguish unfamiliar objects from background when both match known prompts weakly. We mine candidate regions with the full dictionary and retain factors that respond consistently to both annotated objects and mined regions. Pooling these responses provides evidence of object presence even when the detector cannot name the object. SAE-OVOW achieves the highest unknown recall among the evaluated methods on all six discovery tasks across M-OWODB and S-OWODB. Across four additional frozen detectors on M-OWODB, recall improves over uncertainty alone, although known-class mAP declines slightly in most comparisons. On M-OWODB Task~1, replacing the selected factors at a fixed budget reduces recall, and restoring half of them recovers most of the loss. The remaining challenge is to rank complete objects above background regions and isolated parts that also activate these factors.

\phantomsection
\addcontentsline{toc}{section}{References}
\bibliographystyle{ieeetr}
\bibliography{references}
\end{document}